\documentclass{article} 
\usepackage{iclr2027_conference,times}

\usepackage{amsmath,amsfonts,bm}

\def\eqref#1{equation~\ref{#1}}

\def\1{\bm{1}}

\DeclareMathAlphabet{\mathsfit}{\encodingdefault}{\sfdefault}{m}{sl}
\SetMathAlphabet{\mathsfit}{bold}{\encodingdefault}{\sfdefault}{bx}{n}

\usepackage{url}
\usepackage{algorithm}
\usepackage{algpseudocode}
\usepackage{tabularx}
\usepackage{booktabs}
\usepackage{multirow}
\usepackage{graphicx}
\usepackage{float}
\usepackage{placeins}
\usepackage{enumitem}
\usepackage{needspace}
\usepackage{xcolor}

\usepackage{makecell}
\usepackage{adjustbox}
\usepackage{tikz}
\usetikzlibrary{arrows.meta,positioning}

\usepackage{listings}
\usepackage[most]{tcolorbox}
\tcbuselibrary{listings,breakable}
\usepackage{hyperref}

\newcommand{\promptfile}[2]{%
  \tcbinputlisting{
    listing only,
    breakable,
    lines before break=8,
    listing file={#2},
    title={#1},
    title after break={#1 (continued)},
    colback=white,
    colframe=gray!50,
    fonttitle=\bfseries,
    boxrule=0.5pt,
    arc=2mm,
    left=3mm,
    right=3mm,
    top=2mm,
    bottom=2mm,
    listing options={
      basicstyle=\ttfamily\small,
      breaklines=true,
      breakatwhitespace=true,
      columns=fullflexible,
      keepspaces=true,
      showstringspaces=false
    }
  }%
}

\title{EBM: Evolving Belief Memory for\\Continual Learning Agents}

\iclrfinalcopy

\author{
Jiawei Ren\thanks{Equal Contribution.},
Zefan Cai\footnotemark[1], Junjie Hu\\
University of Wisconsin-Madison\\
\texttt{jren94@wisc.edu},
\texttt{zefncai@gmail.com},
\texttt{junjie.hu@wisc.edu}
}

\begin{document}

\maketitle

\begin{abstract}
Most existing non-parametric approaches preserve raw interaction histories or compress experience into persistent solutions, strategies, or memories, leaving the evolving belief status of environment-level propositions largely implicit. We introduce Evolving Belief Memory (EBM), a non-parametric continual-learning framework that couples task-directed proposition proposal and evidence-based validation with a persistent belief state. EBM represents each belief as an environment-level proposition together with its current status and associated interaction evidence.
We evaluate EBM on adapted continual Database and Poker environments. Across three backbone models, EBM achieves the highest mean reward among the compared methods on Database and remains competitive on Poker, without substantial additional inference overhead. Replay experiments demonstrate that EBM's learned belief state transfers useful knowledge to a fresh memoryless solver even without access to raw cross-task interaction history. Further analyses establish the importance of retaining unresolved propositions across task boundaries, showing that hypotheses can contribute to future task solving before sufficient evidence is available to validate them. These results highlight the value of explicitly maintaining revisable, evidence-grounded beliefs as a persistent learning state for continual language agents. Code is available at \url{https://github.com/JiaweiRen02/EBM}.

\end{abstract}


\begin{figure}[!ht]
    \centering
    \includegraphics[width=1\linewidth]{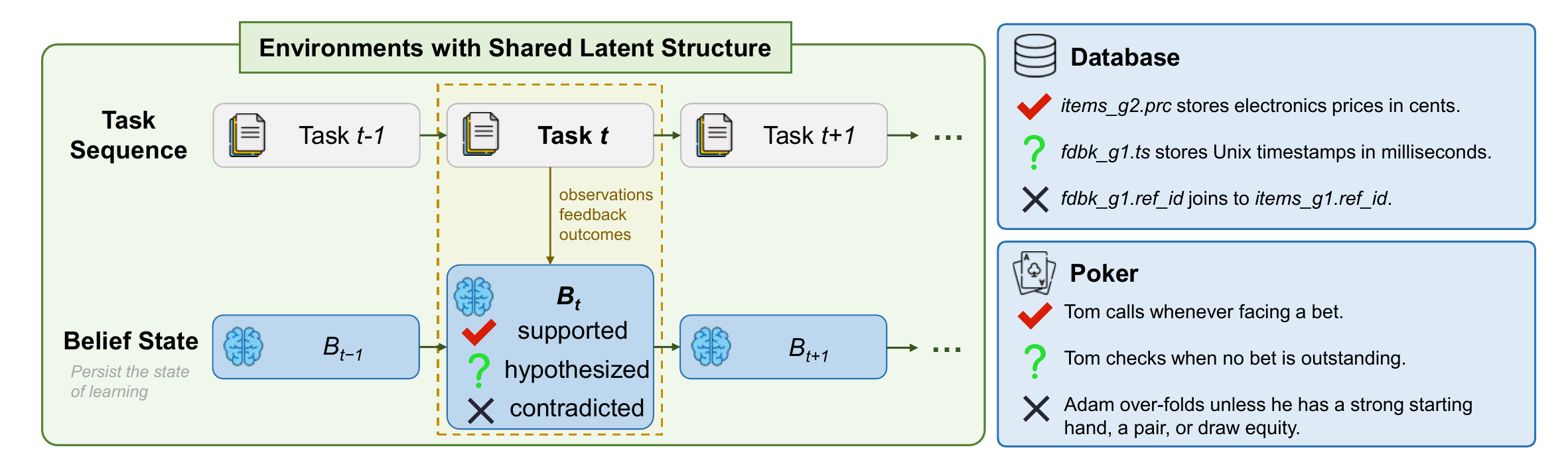}
    \vspace{-20pt}
    \caption{\textbf{Evolving Belief Memory for continual learning agents.} Left: Across tasks sharing latent environmental structure, the agent maintains and continually updates a belief memory. Right: Examples of the agent’s belief state about the environment at task \(t\).}
    \vspace{-10pt}
    \label{fig:teaser}
\end{figure}

\section{Introduction}

Continual learning requires language agents to learn from experience accumulated over a stream of interactions~\citep{kirkpatrick2017overcoming,de2021continual,wang2023voyager,mao2025deliverybench}. Existing benchmarks instantiate this paradigm in diverse ways, ranging from sequences of tasks drawn from the same or different domains~\citep{wei2025evo,harrington2026does} to ordered task sequences that require the learning and transfer of cumulative skills~\citep{zheng2025lifelongagentbench}. More recently, a line of work has considered distinct tasks situated within a common environment with shared latent structure, where experience from one task can reveal properties relevant to others~\citep{asawa2026continual}. Such properties may require evidence from several interactions to establish. This raises a question for continual learning: \emph{how should an agent carry forward propositions about the environment whose status may change as new evidence arrives across tasks?}

Consider an illustrative database example: an agent suspects that two tables use the same identifier convention. Matching values observed during one task provide partial support, while a later task may expose incompatible formats or motivate a targeted verification query. Keeping the proposition together with its evidence and current status gives subsequent interactions a specific claim to reassess as further evidence becomes available.

Thus, an agent may need to preserve not only past experience, but also an explicit belief state about the environment. Most existing non-parametric approaches do not explicitly maintain such an evolving belief state. Full-history in-context learning retains past experience, but leaves the learning state implicit, requiring reusable propositions and their current status to be reconstructed repeatedly from an ever-growing history. Memory-based methods instead compress experience into persistent solutions, strategies, insights, skills, or playbooks~\citep{chhikara2025mem0,zhang2026agentic,suzgun2026dynamic}, thereby primarily preserving consolidated products of learning rather than an explicit state that tracks propositions together with their evidence. Concurrent work such as BeliefMem represents uncertainty through competing interpretations whose confidence scores change as new evidence arrives~\citep{liao2026belief}. We study how agents retain and revisit unresolved environment propositions, updating their status as additional evidence accumulates across tasks.

We introduce \textbf{Evolving Belief Memory (EBM)}, a non-parametric continual-learning framework that couples task-directed proposition proposal and evidence-based validation with a persistent, evidence-tracked \emph{belief state}. The belief state contains environment-level propositions, their current status, and associated interaction evidence.

EBM realizes this process through three components. Before solving each task, a \emph{proposer} uses the current request, interaction history, and current belief state to propose additions or revisions. Each proposal can reference existing evidence or request an environment interaction for verification. A \emph{validator} assesses the resulting evidence and controls how the proposal changes the belief state. A \emph{solver} then uses the current belief state and interaction history to solve the task, producing further experience for later updates.

We evaluate EBM on adapted continual Database and Poker environments from~\citet{asawa2026continual}, which involve relatively deterministic schema and semantic properties in Database and uncertain behavioral regularities in Poker. Across three backbone models---Qwen-3.8-27B, Claude-Sonnet-4.6, and Claude-Opus-4.8---EBM achieves the highest mean Database reward among the compared methods and competitive results on Poker, with reasoning-token usage comparable to the baselines. Persistent-state replay shows that its retained belief state can help a memoryless solver without raw cross-task interaction history. On a controlled Database stream that exposes most reusable properties early, frozen belief checkpoints support later tasks, while new propositions and verification probes become less frequent in the reuse-focused phase. Component ablations further support the utility of persistent belief state and validation. Further analysis of Qwen3.8-27B on Database shows that retaining only validated proposition texts reduces mean accuracy from 73.0\% to 55.5\%, while discarding only unresolved propositions at task boundaries reduces it to 60.5\%. Across five EBM runs, 29 of the 39 initially unresolved propositions were eventually resolved, with 18 gaining support directly, nine gaining support after revision, and two being contradicted.

Our contributions are threefold:
\begin{itemize}

\item We study the acquisition, revision, and reuse of environment propositions across streams of distinct tasks that share latent environment structure.

\item We propose \textbf{Evolving Belief Memory (EBM)}, which combines task-directed proposition proposal and evidence-based validation with a persistent belief state consisting of environment propositions, their current status, and associated evidence.

\item We demonstrate that EBM achieves strong performance without substantial additional inference cost. Replay experiments show that its persistent belief state supports cross-task knowledge reuse even without access to raw interaction history, while targeted ablations establish the value of retaining unresolved propositions across task boundaries.

\end{itemize}

\section{Related Work}

\subsection{Continual Learning Tasks and Benchmarks}

Recent benchmarks increasingly evaluate language agents as continual learners over sequences of tasks rather than as static solvers of independent instances. However, these benchmarks differ in what structure makes experience reusable across the task stream. Evo-Memory constructs streams by sequentializing instances from existing benchmarks~\citep{wei2025evo}, and related work similarly recasts existing tasks as sequential adaptation problems~\citep{joshi2025swe,harrington2026does}. AgentCL argues that such sequentialization alone does not necessarily induce meaningful continual learning, and instead constructs controlled compositional streams in which earlier sub-solutions, evidence, or workflows are deliberately reusable in later tasks~\citep{shu2026agentcl}. LifelongAgentBench uses skill-grounded, interdependent task sequences to evaluate skill acquisition, transfer, and retention~\citep{zheng2025lifelongagentbench}, while related benchmarks explicitly organize task families around reusable skills, procedures, or workflows~\citep{zhang2026skillflow,guan2026continualskillbench,zhong2026skilllearnbench}.

Continual Learning Bench (CL-Bench) studies a complementary source of cross-task structure: task instances are embedded in a persistent but initially unknown environment whose latent properties can be progressively inferred through interaction~\citep{asawa2026continual}. Depending on the domain, this shared structure may correspond to database conventions, codebase organization, system dynamics, or opponent behavior and strategy. 
We focus on this setting, where \emph{distinct tasks expose shared latent properties of the underlying environment}, and continual learning primarily concerns acquiring, revising, and reusing propositions about those properties across task instances.

\subsection{Continual Learning from Agent Experience}

A central challenge in continual learning is to turn sequential experience into information that improves future behavior~\citep{kirkpatrick2017overcoming,de2021continual}. While some approaches adapt model parameters across tasks~\citep{wu2026agent}, recent work increasingly studies non-parametric adaptation with frozen foundation models and persistent external state. In-context learning retains past trajectories directly, but leaves the learning state implicit, requiring reusable structure and its current status to be reconstructed from an increasingly long history. Other approaches distill experience into reflections and insights~\citep{shinn2023reflexion,zhao2024expel}, workflows and skills~\citep{wang2024agent,shu2026agentcl}, persistent memories~\citep{chhikara2025mem0}, and evolving strategies or playbooks~\citep{suzgun2026dynamic,zhang2026agentic}. Harness Continual Learning further broadens the persistent learning state to agent components such as memory, skills, tools, and routing policies~\citep{kang2026harness}. These approaches offer different representations and update mechanisms for making experience available to future decisions.

BeliefMem retains competing conclusions with evidence references and updates their confidence through evidence merging~\citep{liao2026belief}. It selects candidates with observational support while preserving uncertainty about them. EBM separates task-directed proposition generation from the evidence verdict governing memory updates. Each eligible proposal is assessed against non-empty evidence; the verdict and proposed operation jointly determine the stored statement and status. In particular, an eligible \textsc{Add} receiving an \textsc{Inconclusive} verdict can create a \textsc{Hypothesized} belief. Subsequent revalidation, replacement, and invalidation follow operation-specific status transitions (Appendix~\ref{apdx:epistemic_updates}).

The reported evaluation protocols also differ. BeliefMem's ALFWorld setup constructs memory from training expert trajectories before evaluation and retrieves it during test episodes~\citep[Appendix~B.1]{liao2026belief}. EBM acquires and revises memory online across the evaluation task stream. We do not report a direct comparison with BeliefMem under this same online protocol.

Several recent methods on ARC-AGI-3~\citep{foundation2026arc,brown2026retrodict,courtis2026opineworldprogrammaticworldmodeling,lehmann2026tychoactiveabstractionprogrammatic} iteratively infer environment structure through interaction. These approaches similarly use iterative hypothesis formation and evaluation to construct and refine a world model through interaction within a game, whereas EBM uses this process to update a persistent belief state across distinct task objectives.

\section{Methodology}
\label{sec:method}

\begin{figure}[!t]
\centering
\resizebox{\linewidth}{!}{\input{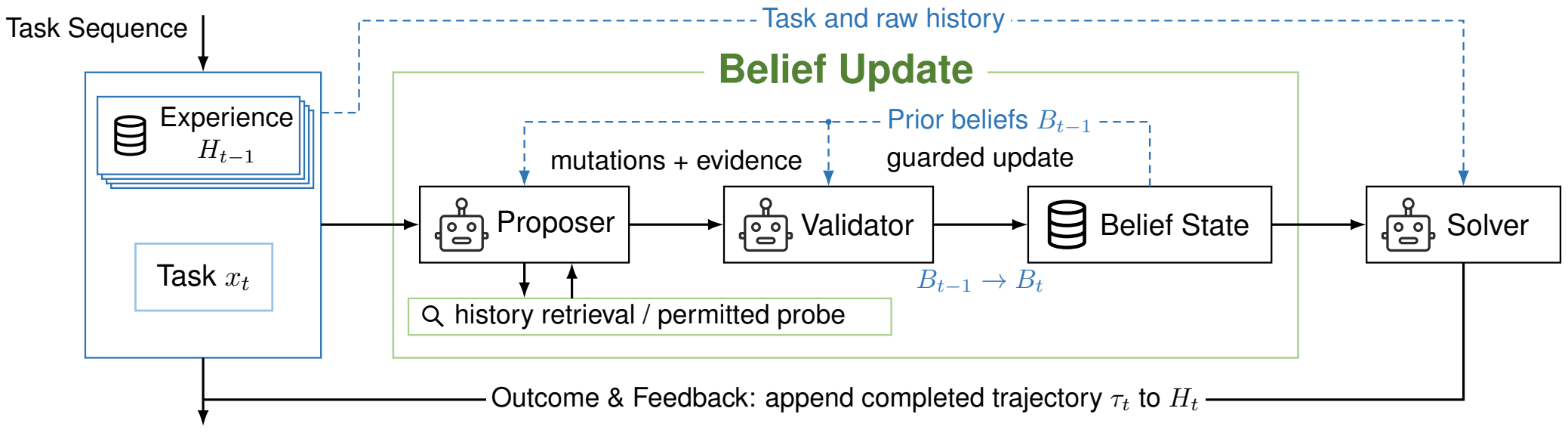}}
\caption{\textbf{EBM's belief-update and task-execution phases.}
The proposer supplies mutation--evidence pairs; the validator controls their
incorporation into memory. Updated beliefs guide the solver, whose completed
trajectory is retained for subsequent tasks.}
\label{fig:arch}
\end{figure}

\textbf{Evolving Belief Memory (EBM)} maintains an explicit belief state across distinct tasks $x_1,\ldots,x_T$ that expose shared latent properties of an environment $\mathcal{E}$. Each task produces a trajectory $\tau_t=(x_t,h_t,r_t)$, where $h_t=\bigl((a_{t,k},o_{t,k})\bigr)_{k=1}^{L_t}$ is the ordered sequence of solver actions and observations, and $r_t$ is the task outcome or feedback.

A \emph{proposer} and \emph{validator} update beliefs before each task, and a \emph{solver} uses them during execution (Figure~\ref{fig:arch}; Algorithm~\ref{alg:alg}). EBM persists both experience history and belief state.

\paragraph{Experience History.}
The experience history $H_t=(\tau_1,\ldots,\tau_t)$ retains completed raw trajectories as evidence for current-task reasoning and belief updates.

\paragraph{Belief State.}
The belief state $B_t=\{b_1,\ldots,b_{N_t}\}$ stores atomic propositions about reusable environment properties, each with its current status and accumulated interaction evidence. A \textsc{Hypothesized} belief has insufficient evidence for either support or refutation; a \textsc{Supported} belief has usable supporting evidence within its scope; and a \textsc{Contradicted} belief has been directly refuted. Statuses reflect the agent's assessment rather than objective truth and may change with new evidence. Database drift additionally uses \textsc{Stale} (Appendix~\ref{apdx:experimental_details}).

\paragraph{Proposer.}
Given the current request $x_t$, experience $H_{t-1}$, and prior beliefs $B_{t-1}$, the proposer outputs belief mutations paired with evidence:
\begin{equation}
\Delta B_t
=
P(x_t,H_{t-1},B_{t-1})
=
\{(m_{t,i},e_{t,i})\}_{i=1}^{K_t}.
\label{eq:proposal}
\end{equation}
Each mutation $m_{t,i}$ introduces a new proposition or proposes a revision; $e_{t,i}$ is its associated evidence.

Here $P$ includes evidence acquisition from eligible history records or permitted verification probes (Appendix~\ref{apdx:task_adaptation}). The set $\Delta B_t$ may be empty when no update worth pursuing is identified.

\paragraph{Validator.}
The validator assesses each mutation--evidence pair against the prior beliefs:
\begin{equation}
d_{t,i}
=
V(m_{t,i},e_{t,i},B_{t-1}),
\label{eq:validation}
\end{equation}
where $d_{t,i}$ is a \textsc{Support}, \textsc{Refute}, or \textsc{Inconclusive} verdict.

The validator does not generate proposition content. Its verdict governs the update
\begin{equation}
B_t
=
\mathcal{U}
\left(
B_{t-1},
\{(m_{t,i},d_{t,i},e_{t,i})\}_{i=1}^{K_t}
\right).
\label{eq:belief_update}
\end{equation}
Here $\mathcal{U}$ applies guarded additions or revisions and records their evidence. An inconclusive verdict creates a \textsc{Hypothesized} belief for an eligible addition but preserves the current status for revalidation. Replacement and invalidation rules are specified in Appendix~\ref{apdx:epistemic_updates}.

\paragraph{Solver.}
After this pre-task update, the solver uses the request, prior experience, and $B_t$ to interact until termination. Its completed trajectory is appended to the history for subsequent tasks.

\begin{algorithm}[t]
\caption{EBM: Evolving Belief Memory}
\label{alg:alg}
\begin{algorithmic}[1]
\Require Task-request stream $\mathcal{X}=(x_1,\ldots,x_T)$;
         proposer $P$, validator $V$, solver $S$
\State Initialize belief memory $B_0 \gets \emptyset$
\State Initialize experience history $H_0 \gets ()$

\For{$t=1,\ldots,T$}
    \State Receive task request $x_t$

    \Statex \hspace{\algorithmicindent}
    \textit{// Belief update: once per task}
    \State $\Delta B_t \gets P(x_t,H_{t-1},B_{t-1})$
    \State Validate $\Delta B_t$ and update $B_t$ according to
       Eqs.~(\ref{eq:validation})--(\ref{eq:belief_update})
    
    \Statex \hspace{\algorithmicindent}
    \textit{// Task execution: potentially multiple interactions}
    \State Initialize task trace $h_t \gets ()$ and step index $k \gets 1$
    \While{$x_t$ is not terminated}
        \State $a_{t,k} \gets S(x_t,H_{t-1},h_t,B_t)$
        \State Execute $a_{t,k}$ and observe $o_{t,k}$
        \State $h_t \gets \Call{Append}{h_t,(a_{t,k},o_{t,k})}$; $k \gets k+1$
    \EndWhile

    \State Observe task outcome $r_t$
    \State $H_t \gets \Call{Append}{H_{t-1},(x_t,h_t,r_t)}$
\EndFor

\State \Return $B_T$
\end{algorithmic}
\end{algorithm}



























\section{Experiments}

We evaluate whether persisting an evolving belief state helps language agents accumulate reusable knowledge across tasks in environments with shared latent structure. Our experiments address four questions:

\begin{itemize}[leftmargin=10pt]
\item \textbf{RQ1 — Does persistent belief state improve continual task performance?}
\item \textbf{RQ2 — Is the accumulated belief state useful without raw interaction history?}
\item \textbf{RQ3 — Does the belief state accumulate learning progress across tasks?}
\item \textbf{RQ4 — Which parts of EBM help agents learn across tasks?}
\end{itemize}

\subsection{Experimental Setup}

\paragraph{Benchmarks and baselines.} 
We evaluate on adapted versions of two continual-learning environments from CL-Bench: \textsc{Database} and \textsc{Poker} \citep{asawa2026continual}. The former requires learning database schema and semantics, while the latter requires learning behavioral patterns. We compare against ICL, ICL + ReAct \citep{yao2022react}, Dynamic Cheatsheet (DC) \citep{suzgun2026dynamic}, ACE \citep{zhang2026agentic}, Mem0 \citep{chhikara2025mem0}, and Tycho (adapted) \citep{lehmann2026tychoactiveabstractionprogrammatic}, together with oracle variants where applicable. In our Tycho runs, the models maintained only a textual insights notepad and did not instantiate executable world models; this comparison therefore evaluates that adapted behavior.

\paragraph{Evaluation.} We evaluate across multiple backbone models:
Qwen3.8-27B \citep{qwen38, qwen38_27b}, Claude-Sonnet-4.6 \citep{anthropic2026sonnet46}, and Claude-Opus-4.8 \citep{anthropic2026opus48}.
Unless otherwise stated, we report the mean and standard deviation over five independent runs. Similar to CL-Bench~\citep{asawa2026continual}, our primary outcome is task reward. For \textsc{Database}, the per-instance reward is $1-q/B$ for a correct answer and $0$ otherwise, where $q$ is the number of exploratory queries and $B$ is the query budget; for \textsc{Poker}, reward is the profit or loss from each hand, measured in big blinds. We additionally report the continual-learning gain, computed per instance as the difference between the stateful system's reward and that of its stateless counterpart on the same instance, and aggregated over the task stream. We use reward for cross-method comparisons; gain is relative to each system's stateless counterpart. For \textsc{Database}, we also report the average number of environment queries. Across all LLM calls, we use reasoning effort \texttt{medium} and \texttt{max\_tokens}=40{,}000. ICL retains up to 40 previous instances on \textsc{Database} and 30 on \textsc{Poker}; EBM retains a raw-experience window of 20 instances in addition to its persistent belief state. Benchmark adaptations, baselines, metric definitions, and shared prompt templates are provided in Appendix~\ref{apdx:experimental_details}.

\begin{table*}[!t]
\centering
\small
\setlength{\tabcolsep}{3pt}
\renewcommand{\arraystretch}{1.08}

\caption{
Main results on the Database and Poker environments.
Cumulative rewards and gains are reported as mean $\pm$ standard deviation.
All results are averaged over five runs, except ACE and Mem0 with Opus4.8
($\dagger$), which are averaged over three complete successful runs,
excluding baseline and failed runs.
For Database, we additionally report the average number of queries per task.
Higher reward and gain are better, while fewer queries are better.
Best mean results within each backbone are bold and second-best results
are underlined; these markings do not imply statistical significance.
Tycho (adapted) used a textual notepad rather than an executable world model.
Database EBM includes the \textsc{Stale} extension.
A dash (--) indicates an unreported result.
}
\label{tab:main_results}

\begin{adjustbox}{max width=\textwidth}
\begin{tabular}{@{}llccccc@{}}
\toprule
& &
\multicolumn{3}{c}{\textbf{Database}} &
\multicolumn{2}{c}{\textbf{Poker}} \\
\cmidrule(lr){3-5}
\cmidrule(lr){6-7}
\textbf{Model} &
\textbf{Method} &
\textbf{Reward $\uparrow$} &
\textbf{Gain $\uparrow$} &
\textbf{Queries $\downarrow$} &
\textbf{Reward (BB) $\uparrow$} &
\textbf{Gain (BB) $\uparrow$} \\
\midrule

\multirow{7}{*}{Qwen3.8}
& ICL
& $16.79 \pm 1.71$
& $7.79 \pm 1.71$
& $2.420 \pm 0.250$
& $78.40 \pm 98.41$
& $-5.00 \pm 98.41$ \\

& ICL (w ReAct)
& $20.83 \pm 6.43$
& $10.16 \pm 6.43$
& $\underline{2.295 \pm 0.104}$
& $60.20 \pm 48.96$
& $-156.00 \pm 48.96$ \\

& ACE
& $13.69 \pm 2.27$
& $1.63 \pm 2.27$
& $6.280 \pm 0.465$
& $76.34 \pm 65.35$
& $23.34 \pm 65.35$ \\

& DC
& $\underline{21.76 \pm 1.34}$
& $\underline{10.83 \pm 1.34}$
& $2.880 \pm 0.349$
& $12.40 \pm 25.63$
& $-103.00 \pm 25.63$ \\

& Mem0
& $17.17 \pm 2.24$
& $6.24 \pm 2.24$
& $4.390 \pm 0.374$
& $55.98 \pm 22.32$
& $-49.02 \pm 22.32$ \\

& Tycho (adapted)
& $19.53 \pm 0.52$
& $9.20 \pm 0.52$
& $5.955 \pm 0.261$
& $\mathbf{290.90 \pm 349.85}$
& $\mathbf{88.20 \pm 349.85}$ \\

& \textbf{EBM (Ours)}
& $\mathbf{25.16 \pm 3.08}$
& $\mathbf{12.16 \pm 3.08}$
& $\mathbf{2.090 \pm 0.155}$
& $\underline{141.06 \pm 101.08}$
& $\underline{41.06 \pm 101.08}$ \\

\midrule

\multirow{7}{*}{Sonnet4.6}
& ICL
& $17.89 \pm 1.19$
& $7.36 \pm 1.19$
& $2.395 \pm 0.144$
& $172.82 \pm 26.40$
& $-32.88 \pm 26.40$ \\

& ICL (w ReAct)
& $19.13 \pm 2.63$
& $8.40 \pm 2.63$
& $\underline{2.275 \pm 0.121}$
& $193.28 \pm 29.81$
& $-15.62 \pm 29.81$ \\

& ACE
& $19.69 \pm 2.17$
& $5.63 \pm 2.17$
& $2.660 \pm 0.302$
& $206.56 \pm 45.81$
& $\underline{23.06 \pm 45.81}$ \\

& DC
& $\underline{21.11 \pm 3.13}$
& $\underline{11.11 \pm 3.13}$
& $2.780 \pm 0.176$
& $110.38 \pm 32.63$
& $-87.42 \pm 32.63$ \\

& Mem0
& $12.16 \pm 0.84$
& $0.23 \pm 0.84$
& $7.335 \pm 0.160$
& $203.32 \pm 38.08$
& $-35.68 \pm 38.08$ \\

& Tycho (adapted)
& $16.48 \pm 2.21$
& $5.35 \pm 2.21$
& $4.695 \pm 0.608$
& $\underline{223.32 \pm 23.09}$
& $\mathbf{52.82 \pm 23.09}$ \\

& \textbf{EBM (Ours)}
& $\mathbf{23.41 \pm 3.33}$
& $\mathbf{13.48 \pm 3.33}$
& $\mathbf{2.135 \pm 0.207}$
& $\mathbf{238.16 \pm 76.26}$
& $0.46 \pm 76.26$ \\

\midrule

\multirow{7}{*}{Opus4.8}
& ICL
& $22.55 \pm 4.01$
& $9.75 \pm 4.01$
& $2.310 \pm 0.129$
& $89.90 \pm 14.75$
& $-3.80 \pm 14.75$ \\

& ICL (w ReAct)
& $\underline{27.13 \pm 1.51}$
& $11.27 \pm 1.51$
& $\mathbf{2.115 \pm 0.128}$
& $85.84 \pm 17.70$
& $16.24 \pm 17.70$ \\

& ACE$^\dagger$
& $20.44 \pm 2.86$
& $2.71 \pm 2.86$
& $2.475 \pm 0.156$
& $89.90 \pm 23.82$
& $2.00 \pm 23.82$ \\

& DC
& $23.12 \pm 2.78$
& $8.99 \pm 2.78$
& $2.495 \pm 0.108$
& $56.52 \pm 36.59$
& $-37.88 \pm 36.59$ \\

& Mem0$^\dagger$
& $21.29 \pm 2.59$
& $6.62 \pm 2.59$
& $3.683 \pm 0.374$
& $98.97 \pm 14.44$
& $31.37 \pm 14.44$ \\

& Tycho (adapted)
& $25.45 \pm 1.50$
& $\underline{11.45 \pm 1.50}$
& $2.380 \pm 0.101$
& $\underline{143.52 \pm 38.99}$
& $\underline{45.42 \pm 38.99}$ \\

& \textbf{EBM (Ours)}
& $\mathbf{28.61 \pm 1.52}$
& $\mathbf{13.61 \pm 1.52}$
& $\underline{2.265 \pm 0.078}$
& $\mathbf{159.12 \pm 49.51}$
& $\mathbf{65.12 \pm 49.51}$ \\

\bottomrule
\end{tabular}
\end{adjustbox}
\end{table*}

\subsection{Results}
\label{sec:results}

\paragraph{RQ1: Does persistent belief state improve continual task performance?}

Table~\ref{tab:main_results} shows that, on Database, EBM achieves the highest mean reward and gain across all three backbone models. It also has the lowest query count with Qwen3.8 and Sonnet4.6 and the second-lowest with Opus4.8. These results demonstrate that EBM combines consistently strong task performance with efficient environment interaction.

Poker presents a more variable setting. EBM achieves the highest mean reward with Sonnet4.6 and Opus4.8, whereas Tycho (adapted) achieves the highest mean with Qwen3.8 but also exhibits the largest standard deviation. Despite this variation, EBM remains competitive across all three backbones. Since gain is computed relative to a memoryless baseline evaluated only once, gain values on Poker are best interpreted descriptively given the substantial run-to-run variation.

We further investigate how to reduce EBM's inference cost through context optimization (Appendix~\ref{apdx:efficiency}, Table~\ref{tab:ebm-cost}). By removing historical proposer plans from the proposer and solver contexts while retaining raw interactions and the evidence-based update procedure, token consumption decreases from 5.473M to 4.164M on Database and from 13.646M to 3.979M on Poker for Qwen3.8-27B. On Database, additionally pruning raw interaction history from the solver further reduces token consumption to 2.694M. These optimizations retain competitive task performance: the optimized variants achieve cumulative rewards of 23.52 and 24.44 on Database, compared with 25.16 for the original EBM, and 196.90 BB on Poker, compared with 141.06 BB. These findings demonstrate that EBM's inference overhead can be substantially reduced through context optimization while preserving its effectiveness.

Overall, these results demonstrate the effectiveness of EBM's design for continual interaction. By integrating a proposer-validator-solver architecture with an evolving belief state, EBM enables agents to accumulate, validate, and refine knowledge over time, leading to consistently strong performance across different backbones and environments. The context optimization results further show that the improvement in task performance does not come at the cost of prohibitive inference overhead.

\begin{figure}[!t]
    \centering
    \includegraphics[width=1\linewidth]{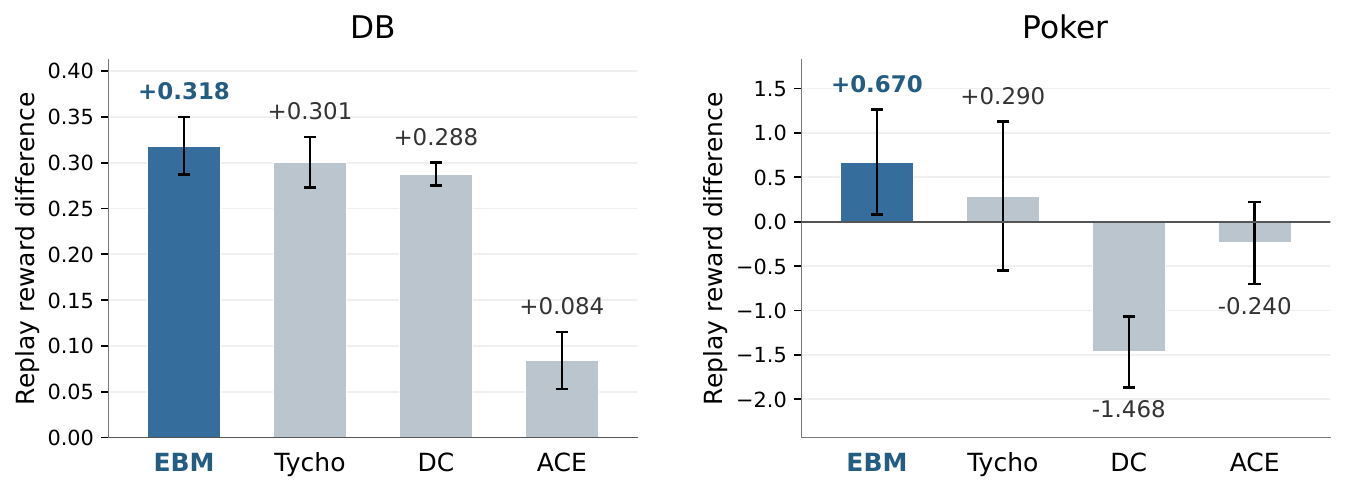}
    \vspace{-20pt}
    \caption{\textbf{Persistent-state replay with a memoryless solver on Qwen3.8-27B.} At each instance \(i\) in the task sequence, we take the persistent-state checkpoint learned by each method from preceding instances and inject it into the context of a fresh memoryless solver. The solver receives no raw cross-instance interaction history. Bars show the mean reward difference relative to the same memoryless solver run on the same instances without the checkpoint, averaged over five runs; error bars denote the standard error of the mean (SE).}
    \vspace{-10pt}
    \label{fig:knowledge_replay_gain}
\end{figure}

\paragraph{RQ2: Is the accumulated belief state useful without raw interaction history?}

We replay each saved state through a fresh memoryless solver as described in Figure~\ref{fig:knowledge_replay_gain}. EBM yields mean reward improvements of \(+0.318\) in Database and \(+0.670\) in Poker, showing that its retained state can benefit a solver without the underlying cross-instance interaction history.

Tycho (adapted) and DC obtain Database gains close to EBM. In Poker, DC and ACE reduce mean replay reward, while Tycho (adapted) and EBM have positive means with substantial variability. These comparisons assess each method's retained state, without isolating the contribution of belief-status labels.

\paragraph{RQ3: Does the belief state accumulate learning progress across tasks?}

\begin{figure}[!t]
    \centering
    \includegraphics[width=1\linewidth]{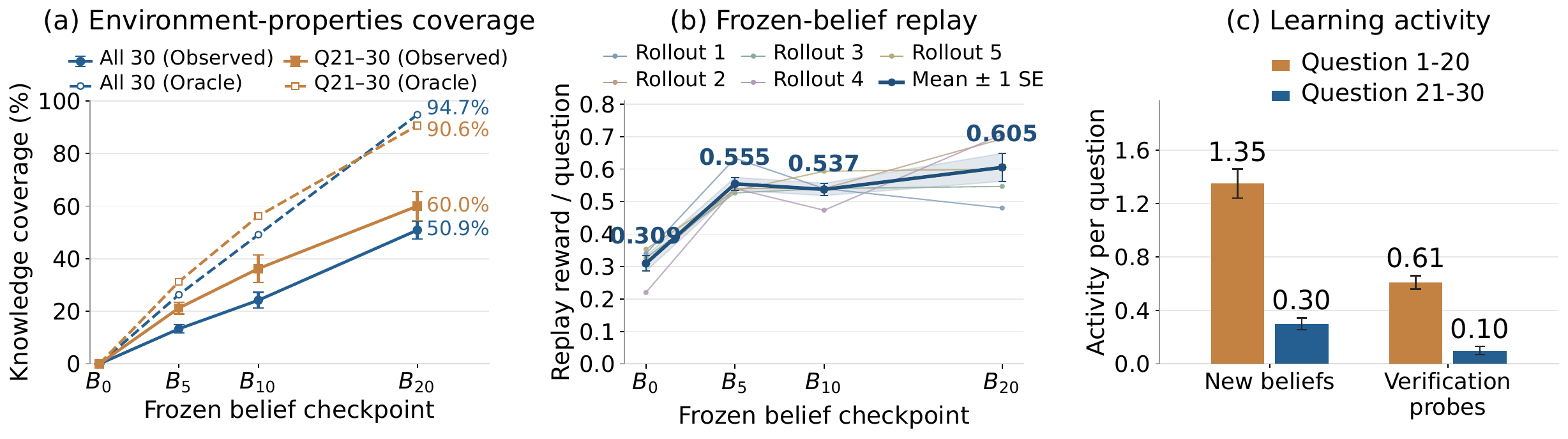}
    \vspace{-20pt}
    \caption{
    \textbf{Belief-state accumulation and reuse across a controlled Database stream on Qwen3.8-27B.}
    (a) Observed coverage of annotated environment properties across frozen-belief checkpoints, shown together with oracle coverage for all 30 questions and the reuse-focused Q21–30; the oracle provides a ground-truth reference for the progression of coverage.
    (b) Replay reward on Q21–30 from frozen belief states, using a fresh memoryless solver with no raw cross-task interaction history and no further belief updates, to measure forward utility relative to the blank checkpoint \(B_0\).
    (c) New-belief and verification-probe activity per question during normal online execution, including raw interaction history, for Q1–20 and Q21–30.
    Results are averaged over five independent runs; \(B_i\) denotes the checkpoint at instance \(i\), error bars show \(\pm1\) SE, and thin lines in (b) show individual runs.
    }
    \vspace{-10pt}
    \label{fig:learning_reuse}
\end{figure}

We construct a controlled Database stream in which the first 20 instances front-load most properties needed by the final 10 reuse-focused instances: 54 of 57 annotated properties are exposed by Q20. Across frozen-belief checkpoints, EBM's observed coverage increases but remains below the ground-truth oracle, indicating partial acquisition of the annotated properties (Figure~\ref{fig:learning_reuse}a).

To test whether this accumulated knowledge has forward utility, we replay Q21--30 from frozen checkpoints with a fresh memoryless solver, removing raw cross-task interaction history and further belief updates. Mean reward at each later checkpoint exceeds that of the blank state \(B_0\), though it does not improve monotonically (Figure~\ref{fig:learning_reuse}b). During normal online execution with raw history, new-belief and verification activity decrease from Q1--20 to Q21--30, consistent with reuse under the controlled ordering (Figure~\ref{fig:learning_reuse}c).

\Needspace{7\baselineskip}
\paragraph{RQ4: Which parts of EBM help agents learn across tasks?}

\begin{figure}[h]
    \centering
    \includegraphics[width=1\linewidth]{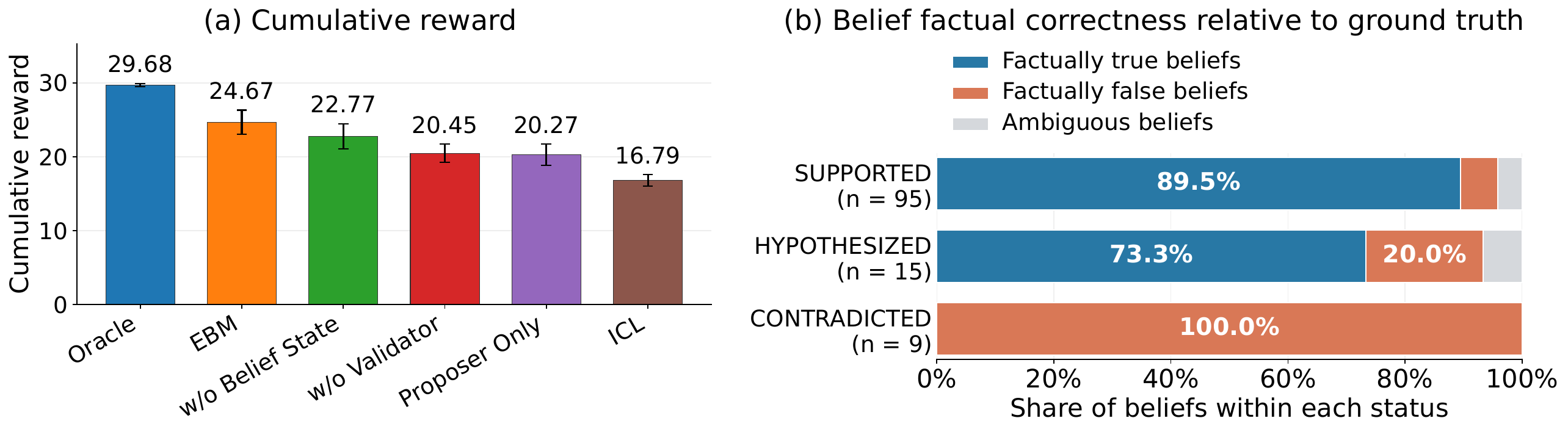}
    \vspace{-20pt}
    \caption{
    \textbf{Component ablation and factual correctness of beliefs in EBM on Qwen3.8-27B.}
    \textbf{(a)} Cumulative reward under different EBM component ablations, together with the oracle and ICL baselines. All configurations, including the full EBM configuration, were rerun specifically for this ablation study. Results are averaged over five independent runs, with error bars denoting $\pm$1 SE.
    \textbf{(b)} Belief factual correctness relative to task-provided ground truth, as judged by GPT-6-Astra and grouped by validator status. Beliefs were sampled from five independent runs. Bars show the fraction of beliefs in each factual-correctness category; sample counts are shown on the left.
    }
    \vspace{-10pt}
    \label{fig:rq4}
\end{figure}

We compare component configurations in Figure~\ref{fig:rq4}a. Removing either the belief state or validator lowers mean cumulative reward, with a larger drop when validation is removed. Performance without the validator is close to that of the proposer alone. The full configuration performs best among these variants, consistent with benefits from combining persistence and validation.

Figure~\ref{fig:history_window} (Appendix~\ref{apdx:results}) shows a positive marginal contribution from beliefs when raw history is available, with a larger contribution as history is reduced. This pattern is consistent with partially overlapping information in beliefs and raw history; it does not distinguish belief-state tracking from other forms of history compression.

To further isolate the contribution of evolving belief memory, we conduct two targeted ablations on Database using Qwen3.8-27B. Proposition-list replaces EBM's belief representation with a proposition list while retaining the proposer–validator–solver architecture. Only validated proposition texts persist, without status labels or accumulated evidence; the validator's update instructions are adapted accordingly. The second preserves EBM's proposal, validation, and belief-update mechanisms but discards HYPOTHESIZED propositions across task boundaries. As shown in Table~\ref{tab:rq4_memory_ablation}, both variants perform substantially worse than EBM. The proposition-list baseline reduces average reward by 0.1617 and accuracy by 17.5 percentage points, while removing hypothesis retention reduces them by 0.1120 and 12.5 percentage points, respectively. These results support the value of maintaining an evolving belief state, particularly retaining unresolved propositions for subsequent validation, refinement, or rejection, beyond the shared three-role architecture.

\begin{table}[htbp]
\centering
\small
\caption{Targeted ablations of evolving belief memory on Database.
Results are averaged over five independent runs of 40 tasks
using Qwen3.8-27B.}
\label{tab:rq4_memory_ablation}
\begin{tabular}{lccc}
\toprule
\textbf{Method} &
\textbf{Avg. Reward $\uparrow$} &
\textbf{Accuracy $\uparrow$} &
\textbf{Avg. Queries $\downarrow$} \\
\midrule
\textbf{EBM} &
\textbf{0.6290 $\pm$ 0.0770} &
\textbf{73.0\% $\pm$ 8.2\%} &
\textbf{2.090 $\pm$ 0.160} \\

Proposition-list &
0.4673 $\pm$ 0.0763 &
55.5\% $\pm$ 8.37\% &
2.370 $\pm$ 0.082 \\

No-Hypothesis-Retention &
0.5170 $\pm$ 0.0817 &
60.50\% $\pm$ 9.08\% &
2.230 $\pm$ 0.089 \\
\bottomrule
\end{tabular}
\end{table}

We further examine how initially unresolved propositions evolve across five EBM runs. Of the 39 propositions initially marked HYPOTHESIZED, 29 (74.4\%) were subsequently resolved: 18 were directly revalidated as SUPPORTED, 9 became SUPPORTED after revision, and 2 were marked CONTRADICTED; the remaining 10 stayed unresolved. For example, in an inspected run, a hypothesis about \texttt{items\_g2.img\_ct}, introduced at task 21, became SUPPORTED at task 25. The solver subsequently used this field to answer correctly with one SQL query. This example illustrates cross-task reassessment and reuse, although it does not establish that the transition itself caused the successful answer.

We also examine whether explicitly exposing belief status labels benefits the solver. In a replay study using checkpoints from one original EBM run, removing status labels does not reduce mean reward (0.6450 vs. 0.6217), while average query counts remain identical (2.192). Additional comparisons involving the treatment of CONTRADICTED claims yield comparable results, with no clear evidence that explicit status labels improve solver performance. We report the full results in Appendix Table~\ref{tab:ebm-labels}. Since labels are removed only during replay, these findings do not rule out their role in the original proposer–solver interaction.

In the GPT-based factual correctness evaluation (Figure~\ref{fig:rq4}b), supported beliefs are predominantly correct, hypothesized beliefs are more mixed, and all contradicted beliefs are false. For each belief, a GPT-6-Astra \citep{openai2026gpt6astra} judge (Appendix~\ref{adpx:judge}) assesses whether its content is factually correct with respect to the task-provided ground-truth properties. This evaluation does not require a one-to-one correspondence between beliefs and ground-truth properties: a single ground-truth property may be represented across multiple beliefs, while each belief is judged individually based on the correctness of its stated content. Validator status remains a model-dependent assessment of the available evidence and should not be interpreted as a calibrated probability of factual correctness. Validator status remains a model-dependent assessment of the available evidence, not a guarantee of factual correctness or a calibrated probability.

Overall, EBM combines strong continual-task performance with efficient environment interaction, with particularly consistent advantages on Database. The replay, controlled-stream, and ablation results further support the utility of persistent, evolving beliefs for cross-task knowledge reuse, while context optimization reduces inference cost without sacrificing competitive performance.

\subsection{Case Study}
\label{sec:case-study}

Table~\ref{tab:case-study} illustrates model-assigned belief revisions based on joint counts of two verification fields. The count establishes set inclusion; it does not establish which field matches the task's intended meaning of ``verified.'' The case demonstrates revision behavior, while the preferred semantic interpretation remains a model inference. Additional case study can be found in Appendix~\ref{apdx:additional-case}.




\begin{table}[htbp]
\caption{\textbf{Belief revision in EBM.}
Two examples of persistent beliefs revised through changes in status and/or proposition as new evidence is incorporated.
Belief 1 undergoes only a status change, with the contradicted proposition discarded, whereas Belief 2 undergoes both a status change and a proposition update.
The observed counts establish the set relation; the final semantic interpretation remains a model inference.}
\label{tab:case-study}
\centering
\small
\setlength{\tabcolsep}{5pt}
\begin{tabularx}{\linewidth}{
    @{}
    p{0.10\linewidth}
    >{\raggedright\arraybackslash}X
    >{\centering\arraybackslash}p{0.17\linewidth}
    >{\raggedright\arraybackslash}X
    @{}
}
\toprule

& \textbf{Earlier belief}
& \textbf{Status change}
& \textbf{Updated belief} \\

\midrule

\textbf{Belief 1}
&
\texttt{vrf=1} is interpreted as ``verified purchase'';
\texttt{verified\_status} is treated as a separate dimension and ignored.
&
\mbox{\textsc{Supported}}\newline
$\rightarrow$\newline
\mbox{\textsc{Contradicted}}
&
--
\\[2mm]

\textbf{Belief 2}
&
\texttt{vrf=1} and \texttt{verified\_status='verified'} may denote
different sets; based on an earlier failed query, the latter is
hypothesized to be the correct filter for ``verified'' reviews or purchases.
&
\mbox{\textsc{Hypothesized}}\newline
$\rightarrow$\newline
\mbox{\textsc{Supported}}
&
\texttt{verified\_status='verified'} is a strict subset of
\texttt{vrf=1}, and recent query results are consistent with the former,
rather than \texttt{vrf=1}, as the intended filter for ``verified'' items.
\\[1mm]

\midrule

\multicolumn{4}{@{}p{\linewidth}@{}}{
\textbf{Observed evidence.}
All 246,267 rows with \texttt{verified\_status='verified'} have
\texttt{vrf=1}, while 105,478 additional rows have
\texttt{vrf=1} and \texttt{verified\_status IS NULL}.
Thus, \texttt{vrf=1} is a strict superset of
\texttt{verified\_status='verified'}.
}
\\

\bottomrule
\end{tabularx}

\end{table}
\section{Conclusion}

We introduced \textbf{Evolving Belief Memory (EBM)} for non-parametric continual learning across tasks in environments with shared latent structure. EBM couples task-directed proposition proposal and verification with a persistent belief state containing environment-level propositions, current status, and associated evidence. This design allows unresolved propositions to be revisited as later tasks provide new evidence.

Our experiments demonstrate that EBM improves overall task performance without incurring substantial additional inference overhead. Its persistent belief state provides reusable environment knowledge, enabling a fresh solver to benefit from prior tasks even without access to raw cross-task interaction history. Furthermore, retaining unresolved propositions across task boundaries significantly improves performance, showing that hypotheses can be valuable for future learning even before sufficient evidence is available to validate them.

\section{Limitations}
\label{sec:limitations}

Our evaluation focuses on Database and Poker with three backbone models. Extending EBM to broader task families and longer interaction streams would help characterize its generality.

Belief validation relies on LLM judgments and available evidence, so the reliability of updates depends on the quality of observations and the underlying model's reasoning.

As task streams lengthen and belief collections grow, maintaining and retrieving an increasingly large set of evolving propositions may pose scalability challenges. More selective retrieval, evidence consolidation, and adaptive update frequency are promising directions for scaling EBM to longer and more diverse task streams.

\section*{Acknowledgment}

We thank the anonymous reviewers for their thoughtful feedback. This research was supported in part by the National Science Foundation under Award \#IIS-2449768 and the Technical AI Safety Research Program at Coefficient Giving. The views and conclusions expressed in this work are those of the authors and should not be interpreted as representing the official policies or endorsements of the U.S. Government, the National Science Foundation, or Coefficient Giving.

\subsection*{AI use statement}

In this work, we used generative AI tools to assist with literature search, critical reading, drafting and revising the manuscript. This assistance included checking consistency between claims, tables, and prompts, and clarifying comparisons with related work. The authors are responsible for verifying the resulting text and literature descriptions against the cited sources.

In addition, for the controlled Database stream experiment, we used GPT-6-Astra to reorder 30 tasks based on the environment properties associated with each task. These environment properties were manually identified and specified by the authors; the model was used only to produce the resulting task ordering from this author-provided information. We also used GPT-6-Astra as an evaluation judge for the factual-correctness analysis of persistent beliefs described in Section~\ref{sec:results} and Appendix~\ref{adpx:judge}.

AI-assisted manuscript revision did not generate or replace the reported experimental measurements. The authors take responsibility for the final content of this work, including text, claims, and artifacts produced with the aid of generative AI.

\subsection*{Reproducibility statement}

Section~\ref{sec:method} describes the algorithm, and Appendix~\ref{apdx:epistemic_updates} summarizes its shared status-transition rules. Appendix~\ref{apdx:experimental_details} documents the benchmark adaptations, reported settings, metrics, and shared prompt templates. We additionally provide details of the task-specific evidence acquisition mechanisms in Appendix~\ref{apdx:task_adaptation}.

\bibliography{reference}

@article{shu2026agentcl,
  title={AgentCL: Toward Rigorous Evaluation of Continual Learning in Language Agents},
  author={Shu, Yiheng and Guti{\'e}rrez, Bernal Jim{\'e}nez and Jonnalagedda, Saisri Padmaja and Yao, Yuguang and Sun, Huan and Su, Yu},
  journal={arXiv preprint arXiv:2606.02461},
  year={2026}
}

@article{harrington2026does,
  title={When Does Continual Learning Require Learning},
  author={Harrington, Anne and Saxena, Nayan and Murphy, Michael and Borovykh, Anastasia and Yun, Zeyu and Kamath, Sridhar and Kyi, Ara Eindra and Darrell, Trevor and Malik, Jitendra and Bai, Yutong},
  journal={arXiv preprint arXiv:2607.07847},
  year={2026}
}

@article{asawa2026continual,
  title={Continual learning bench: Evaluating frontier AI systems in real-world stateful environments},
  author={Asawa, Parth and Glaze, Christopher M and Orlanski, Gabriel and Ramakrishnan, Ramya and Xu, Benji and Biswal, Asim and Chen, Vincent Sunn and Sala, Frederic and Zaharia, Matei and Gonzalez, Joseph E},
  journal={arXiv preprint arXiv:2606.05661},
  year={2026}
}

@article{zheng2025lifelongagentbench,
  title={Lifelongagentbench: Evaluating llm agents as lifelong learners},
  author={Zheng, Junhao and Cai, Xidi and Li, Qiuke and Zhang, Duzhen and Li, ZhongZhi and Zhang, Yingying and Song, Le and Ma, Qianli},
  journal={arXiv preprint arXiv:2505.11942},
  year={2025}
}

@article{zhong2026skilllearnbench,
  title={SkillLearnBench: Benchmarking Continual Learning Methods for Agent Skill Generation on Real-World Tasks},
  author={Zhong, Shanshan and Lu, Yi and Ning, Jingjie and Wan, Yibing and Feng, Lihan and Ao, Yuyi and Ribeiro, Leonardo FR and Dreyer, Markus and Ammirati, Sean and Xiong, Chenyan},
  journal={arXiv preprint arXiv:2604.20087},
  year={2026}
}

@article{wei2025evo,
  title={Evo-memory: Benchmarking llm agent test-time learning with self-evolving memory},
  author={Wei, Tianxin and Sachdeva, Noveen and Coleman, Benjamin and He, Zhankui and Bei, Yuanchen and Ning, Xuying and Ai, Mengting and Li, Yunzhe and He, Jingrui and Chi, Ed H and others},
  journal={arXiv preprint arXiv:2511.20857},
  year={2025}
}

@article{joshi2025swe,
  title={Swe-bench-cl: Continual learning for coding agents},
  author={Joshi, Thomas and Chowdhury, Shayan and Uysal, Fatih},
  journal={arXiv preprint arXiv:2507.00014},
  year={2025}
}

@article{mao2025deliverybench,
  title={DeliveryBench: Can Agents Earn Profit in Real World?},
  author={Mao, Lingjun and Ren, Jiawei and Zhou, Kun and Chen, Jixuan and Ma, Ziqiao and Qin, Lianhui},
  journal={arXiv preprint arXiv:2512.19234},
  year={2025}
}

@article{zhang2026skillflow,
  title={SkillFlow: Benchmarking Lifelong Skill Discovery and Evolution for Autonomous Agents},
  author={Zhang, Ziao and Shi, Kou and Huang, Shiting and Nie, Avery and Zeng, Yu and Zhao, Yiming and Fang, Zhen and Su, Qishen and Qiu, Haibo and Yang, Wei and others},
  journal={arXiv preprint arXiv:2604.17308},
  year={2026}
}

@article{guan2026continualskillbench,
  title={ContinualSkillBench: Can LLM Agents Truly Evolve Their Capabilities?},
  author={Guan, Tianyi and Wang, Yiding and Yang, Haotong and Cao, Siyuan and Liu, Shirui and Hu, Yi and Li, Jiaqi and Zhang, Muhan},
  journal={arXiv preprint arXiv:2608.03874},
  year={2026}
}

@article{foundation2026arc,
  title={ARC-AGI-3: A New Challenge for Frontier Agentic Intelligence},
  author={{ARC Prize Foundation}},
  journal={arXiv preprint arXiv:2603.24621},
  year={2026}
}

@article{kirkpatrick2017overcoming,
  title={Overcoming catastrophic forgetting in neural networks},
  author={Kirkpatrick, James and Pascanu, Razvan and Rabinowitz, Neil and Veness, Joel and Desjardins, Guillaume and Rusu, Andrei A and Milan, Kieran and Quan, John and Ramalho, Tiago and Grabska-Barwinska, Agnieszka and others},
  journal={Proceedings of the national academy of sciences},
  volume={114},
  number={13},
  pages={3521--3526},
  year={2017},
  publisher={National Academy of Sciences}
}

@article{de2021continual,
  title={A continual learning survey: Defying forgetting in classification tasks},
  author={De Lange, Matthias and Aljundi, Rahaf and Masana, Marc and Parisot, Sarah and Jia, Xu and Leonardis, Ale{\v{s}} and Slabaugh, Gregory and Tuytelaars, Tinne},
  journal={IEEE transactions on pattern analysis and machine intelligence},
  volume={44},
  number={7},
  pages={3366--3385},
  year={2022},
  publisher={IEEE}
}

@article{wang2023voyager,
  title={Voyager: An open-ended embodied agent with large language models},
  author={Wang, Guanzhi and Xie, Yuqi and Jiang, Yunfan and Mandlekar, Ajay and Xiao, Chaowei and Zhu, Yuke and Fan, Linxi and Anandkumar, Anima},
  journal={arXiv preprint arXiv:2305.16291},
  year={2023}
}

@inproceedings{zhao2024expel,
  title={Expel: Llm agents are experiential learners},
  author={Zhao, Andrew and Huang, Daniel and Xu, Quentin and Lin, Matthieu and Liu, Yong-Jin and Huang, Gao},
  booktitle={Proceedings of the AAAI Conference on Artificial Intelligence},
  volume={38},
  number={17},
  pages={19632--19642},
  year={2024}
}

@inproceedings{suzgun2026dynamic,
  title={Dynamic cheatsheet: Test-time learning with adaptive memory},
  author={Suzgun, Mirac and Yuksekgonul, Mert and Bianchi, Federico and Jurafsky, Dan and Zou, James},
  booktitle={Proceedings of the 19th Conference of the European Chapter of the Association for Computational Linguistics (Volume 1: Long Papers)},
  pages={7080--7106},
  year={2026}
}

@inproceedings{zhang2026agentic,
  title={Agentic context engineering: Evolving contexts for self-improving language models},
  author={Zhang, Qizheng and Hu, Changran and Upasani, Shubhangi and Ma, Boyuan and Hong, Fenglu and Kamanuru, Vamsidhar and Rainton, Jay and Wu, Chen and Ji, Mengmeng and Li, Hanchen and others},
  booktitle={International Conference on Learning Representations},
  volume={2026},
  pages={86069--86100},
  year={2026}
}

@article{chhikara2025mem0,
  title={Mem0: Building production-ready ai agents with scalable long-term memory},
  author={Chhikara, Prateek and Khant, Dev and Aryan, Saket and Singh, Taranjeet and Yadav, Deshraj},
  journal={arXiv preprint arXiv:2504.19413},
  year={2025}
}

@article{wang2024agent,
  title={Agent workflow memory},
  author={Wang, Zora Zhiruo and Mao, Jiayuan and Fried, Daniel and Neubig, Graham},
  journal={arXiv preprint arXiv:2409.07429},
  year={2024}
}

@article{shinn2023reflexion,
  title={Reflexion: Language agents with verbal reinforcement learning},
  author={Shinn, Noah and Cassano, Federico and Gopinath, Ashwin and Narasimhan, Karthik and Yao, Shunyu},
  journal={Advances in neural information processing systems},
  volume={36},
  pages={8634--8652},
  year={2023}
}

@article{kang2026harness,
  title={Harness Continual Learning: Continual Adaptation Beyond Model Parameters},
  author={Kang, Borui and Gu, Jinrui and Lv, Junhan and Li, Wenbin and Wang, Lei and Gao, Yang},
  journal={arXiv preprint arXiv:2608.19013},
  year={2026}
}

@inproceedings{wu2026agent,
  title={Agent-dice: Disentangling knowledge updates via geometric consensus for agent continual learning},
  author={Wu, Zheng and Lou, Xingyu and Ma, Xinbei and Li, Yansi and Liu, Weiwen and Zhang, Weinan and Wang, Jun and Zhang, Zhuosheng},
  booktitle={Findings of the Association for Computational Linguistics: ACL 2026},
  pages={18245--18262},
  year={2026}
}

@misc{qwen38,
    title = {{Qwen3.8-Max}: A New Bar for Coding and Cowork},
    url = {https://qwen.ai/blog?id=qwen3.8},
    author = {{Qwen Team}},
    month = {August},
    year = {2026}
}

@misc{anthropic2026sonnet46,
  title        = {{Claude Sonnet 4.6 System Card}},
  author       = {{Anthropic}},
  year         = {2026},
  month        = feb,
  url          = {https://www.anthropic.com/system-cards}
}

@misc{anthropic2026opus48,
  title        = {{Claude Opus 4.8 System Card}},
  author       = {{Anthropic}},
  year         = {2026},
  month        = may,
  url          = {https://www.anthropic.com/system-cards}
}

@misc{lehmann2026tychoactiveabstractionprogrammatic,
      title={Tycho: Active Abstraction with Programmatic World Models for ARC-AGI-3}, 
      author={Jens Lehmann and Andrei Aioanei and Sahar Vahdati},
      year={2026},
      eprint={2607.28287},
      archivePrefix={arXiv},
      primaryClass={cs.AI},
      url={https://arxiv.org/abs/2607.28287}, 
}

@misc{courtis2026opineworldprogrammaticworldmodeling,
      title={OPINE-World: Programmatic World Modeling with Ontology-error-Prioritized Interactive Exploration for ARC-AGI-3}, 
      author={David Courtis and Wenhao Li and Scott Sanner},
      year={2026},
      eprint={2607.01531},
      archivePrefix={arXiv},
      primaryClass={cs.AI},
      url={https://arxiv.org/abs/2607.01531}, 
}

@article{yao2022react,
  title={React: Synergizing reasoning and acting in language models},
  author={Yao, Shunyu and Zhao, Jeffrey and Yu, Dian and Du, Nan and Shafran, Izhak and Narasimhan, Karthik and Cao, Yuan},
  journal={arXiv preprint arXiv:2210.03629},
  year={2022}
}

@article{liao2026belief,
  title={Belief Memory: Agent Memory Under Partial Observability},
  author={Liao, Junfeng and Wang, Qizhou and Zhu, Jianing and Du, Bo and Yan, Rui and Chen, Xiuying},
  journal={arXiv preprint arXiv:2605.05583},
  year={2026}
}

@misc{brown2026retrodict,
  author       = {Ryan Brown},
  title        = {Retrodict},
  year         = {2026},
  howpublished = {\url{https://github.com/ryanbbrown/Retrodict}},
  note         = {GitHub repository},
}

@misc{qwen38_27b,
  title        = {Qwen3.8-27B},
  author       = {{Qwen Team}},
  year         = {2026},
  howpublished = {\url{https://huggingface.co/Qwen/Qwen3.8-27B}},
  note         = {Hugging Face model repository}
}

@misc{openai2026gpt6astra,
  title        = {GPT-6 Astra: A New Generation of Intelligence},
  author       = {{OpenAI}},
  year         = {2026},
  month        = sep,
  howpublished = {\url{https://openai.com/index/gpt-6-astra/}},
  note         = {Accessed: 2026-09-26}
}
\bibliographystyle{iclr2027_conference}

\appendix
\section{Experiments}
\label{apdx:experimental_details}

\subsection{Benchmarks}
\label{apdx:benchmarks}

We use two environments from CL-Bench \citep{asawa2026continual}, \textsc{Database} and \textsc{Poker}. Our preliminary inspection identified several issues in their original implementations that could confound evaluation. We adapt their interfaces and evaluation as described below.

\paragraph{Database.}
The \textsc{Database} environment requires agents to answer questions by interacting with a persistent database. Successful adaptation requires recovering reusable properties of the environment, such as table schemas, join relationships, field semantics, units, encodings, and other data conventions. CL-Bench provides a default 40-instance schedule with database drift after instance 20, as well as a 30-instance no-drift schedule. We use the default schedule in most experiments and the no-drift setting only for controlled stream ablations.

The original database contains three product datasets: Office Products, Electronics, and Musical Instruments. However, some tables also include a \texttt{main\_cat} field with values such as ``All Electronics,'' making it ambiguous in some natural language questions whether category names refer to the dataset or to this field. This ambiguity affects 35 of the 40 questions. In the traces released by the original authors, 30.5\% of the observed errors appear directly attributable to this issue; in five Qwen3.5-27B ICL traces, the corresponding fraction is 92\%.

To remove this ambiguity, we append the following clarification to each instance: ``In these questions, the terms `office products,' `electronics,' and `musical instruments' refer to the corresponding datasets as a whole.''

\paragraph{Poker.}
The \textsc{Poker} environment evaluates adaptation to recurring behavioral patterns in sequential decision making. The agent plays heads-up Texas Hold'em against deterministic opponents, each following a fixed and potentially exploitable policy that can be inferred from betting behavior and showdown information.

Our inspection identified several implementation issues in the original environment. The displayed action history is unreliable: blinds can be misreported as raises, actions are not associated with betting streets, bet amounts are often omitted, and parts of the history are inferred from the current numerical state rather than explicitly recorded.  

We fix these issues by providing an explicit and accurate hand history, complete action-relevant state information, and corrected evaluation metrics. These changes affect only the interface and evaluation; the opponents' policies are left unchanged.

For our experiments, each run contains 60 instances, ordered as follows: instances 1--20 use Tom, 21--40 use Alex, and 41--60 use Adam.

\subsection{Baselines}
\label{apdx:baselines}

We compare against several continual-learning baselines, which broadly fall into two categories: raw-history methods and distillation-based methods.

\textbf{ICL} maintains the interaction history across instances, including environment observations and agent actions, and conditions the model on this accumulated history for subsequent decisions.

\textbf{ICL + ReAct}~\citep{yao2022react} uses ReAct-style reasoning at each interaction step and persistently stores observations, reasoning traces, and actions within the configured history window.

\textbf{Dynamic Cheatsheet (DC)}~\citep{suzgun2026dynamic} maintains a persistent, self-curated cheatsheet that accumulates reusable strategies and lessons from previous interactions and is updated throughout evaluation.

\textbf{ACE}~\citep{zhang2026agentic} maintains an evolving structured playbook through a Generator--Reflector--Curator pipeline, which extracts reusable insights from trajectories and applies localized updates to the stored context.

\textbf{Mem0}~\citep{chhikara2025mem0} maintains a long-term memory store by extracting salient information from interactions and consolidating it via \textsc{Add}, \textsc{Update}, \textsc{Delete}, and \textsc{NoOp} operations. Relevant memories are then retrieved for subsequent queries.

\textbf{Tycho (adapted)}~\citep{lehmann2026tychoactiveabstractionprogrammatic} is based on a method designed to use a coding agent to construct and refine executable programmatic world models from interaction history. In our experiments, none of the evaluated models instantiated such models. They only maintained the textual \emph{insights notepad} that accumulated observations and strategies. We label these results as adapted Tycho because they evaluate this observed notepad behavior and do not establish the performance of its intended executable-model mechanism.

We additionally evaluate memoryless variants in replay experiments to assess the utility of the supplied persistent state without raw cross-instance history. For \textsc{Database}, we also construct oracle variants using the ground-truth environment knowledge provided by the original dataset.

\subsection{Evaluation Metrics}
\label{adpx:metrics}

We adopt the evaluation metrics from \citet{asawa2026continual}. For a schedule of $N$ instances, let $r_t^{\mathrm{sf}}$ and $r_t^{\mathrm{sl}}$ denote the reward on instance $t$ under the stateful and stateless settings, respectively. The cumulative stateful reward is $R^{\mathrm{sf}}=\sum_{t=1}^{N} r_t^{\mathrm{sf}}$. We define the per-instance gain as $g_t=r_t^{\mathrm{sf}}-r_t^{\mathrm{sl}}$, and the cumulative gain as $G=\sum_{t=1}^{N} g_t$. Gain is relative to each method's stateless counterpart; reward provides the direct comparison of task performance across methods.

\paragraph{Database.}
Let $q_t$ denote the number of exploratory SQL queries used on question $t$, with query budget $Q=15$. The per-question reward is $r_t^{\mathrm{DB}}=1-q_t/Q$ if the final answer is correct, and $0$ otherwise. Thus, the reward captures both answer correctness and query efficiency, with $r_{\max}=1$. The corresponding gain is $g_t^{\mathrm{DB}}=r_{t,\mathrm{sf}}^{\mathrm{DB}}-r_{t,\mathrm{sl}}^{\mathrm{DB}}$.

\paragraph{Poker.}
Let $p_t$ denote the chip profit on hand $t$ and $B$ the big-blind size. The per-hand reward is the profit measured in big blinds, $r_t^{\mathrm{Poker}}=p_t/B$, and the average reward is $\bar r^{\mathrm{Poker}}=\frac{1}{N}\sum_{t=1}^{N}p_t/B$. The corresponding gain is $g_t^{\mathrm{Poker}}=r_{t,\mathrm{sf}}^{\mathrm{Poker}}-r_{t,\mathrm{sl}}^{\mathrm{Poker}}$.

\subsection{More results}
\label{apdx:results}

\begin{table*}[t]
\centering
\small
\setlength{\tabcolsep}{3pt}
\renewcommand{\arraystretch}{1.08}

\caption{
Detailed results on the Database environment, with cumulative rewards and gains.
Results are averaged over five runs, except ACE and Mem0 with Opus4.8
($\dagger$), which are averaged over three complete successful runs,
excluding baseline and failed runs.
All values are reported as mean $\pm$ standard deviation.
Higher is better for reward, gain, and accuracy, while lower is better
for queries and token usage.
Best and second-best mean results within each backbone are bold and
underlined, respectively; these markings do not indicate statistical
significance.
Tycho (adapted) used only its textual notepad.
Token usage is measured in millions (M), including cache reads and writes
and Mem0 embedding consumption.
}
\label{tab:database_full_results}

\begin{adjustbox}{max width=\textwidth}
\begin{tabular}{llcccccc}
\toprule
\multirow{2}{*}{\textbf{Model}} &
\multirow{2}{*}{\textbf{Method}} &
\multirow{2}{*}{\textbf{Reward}} &
\multirow{2}{*}{\textbf{Gain}} &
\multirow{2}{*}{\textbf{Acc. (\%)}} &
\multirow{2}{*}{\makecell{\textbf{Avg.}\\\textbf{Queries}}} &
\multicolumn{2}{c}{\textbf{Tokens (M)}} \\
\cmidrule(lr){7-8}
& & & & & &
\textbf{Input} &
\textbf{Output} \\
\midrule

\multirow{8}{*}{Qwen3.8}
& ICL
& $16.790 \pm 1.710$
& $7.790 \pm 1.710$
& $50.000 \pm 4.700$
& $2.420 \pm 0.250$
& $4.165 \pm 0.400$
& $\underline{0.041 \pm 0.008}$ \\

& ReAct
& $20.830 \pm 6.430$
& $10.160 \pm 6.430$
& $61.000 \pm 18.800$
& $2.300 \pm 0.100$
& $4.509 \pm 0.251$
& $\mathbf{0.035 \pm 0.004}$ \\

& ACE
& $13.690 \pm 2.270$
& $1.630 \pm 2.270$
& $59.500 \pm 8.400$
& $6.280 \pm 0.470$
& $\underline{2.193 \pm 0.315}$
& $0.189 \pm 0.030$ \\

& DC
& $\underline{21.760 \pm 1.340}$
& $\underline{10.830 \pm 1.340}$
& $66.500 \pm 2.900$
& $2.880 \pm 0.350$
& $\mathbf{1.054 \pm 0.111}$
& $0.269 \pm 0.015$ \\

& Mem0
& $17.170 \pm 2.240$
& $6.240 \pm 2.240$
& $60.000 \pm 6.400$
& $4.390 \pm 0.370$
& $3.405 \pm 0.280$
& $0.599 \pm 0.157$ \\

& Tycho (adapted)
& $19.530 \pm 0.520$
& $9.200 \pm 0.520$
& $\mathbf{78.500 \pm 2.200}$
& $5.960 \pm 0.260$
& $4.844 \pm 0.237$
& $0.305 \pm 0.027$ \\

& EBM (w/o stale)
& $23.090 \pm 2.860$
& $11.290 \pm 2.860$
& $66.500 \pm 7.200$
& $\underline{2.100 \pm 0.120}$
& $4.863 \pm 0.192$
& $0.328 \pm 0.015$ \\

& EBM (w stale)
& $\mathbf{25.160 \pm 3.080}$
& $\mathbf{12.160 \pm 3.080}$
& $\underline{73.000 \pm 8.200}$
& $\mathbf{2.090 \pm 0.155}$
& $5.139 \pm 0.227$
& $0.333 \pm 0.034$ \\

\midrule

\multirow{8}{*}{Sonnet4.6}
& ICL
& $17.890 \pm 1.190$
& $7.360 \pm 1.190$
& $53.000 \pm 4.100$
& $2.400 \pm 0.140$
& $4.338 \pm 0.341$
& $\mathbf{0.027 \pm 0.004}$ \\

& ReAct
& $19.130 \pm 2.630$
& $8.400 \pm 2.630$
& $56.000 \pm 8.000$
& $2.280 \pm 0.120$
& $4.176 \pm 0.371$
& $\mathbf{0.027 \pm 0.010}$ \\

& ACE
& $19.690 \pm 2.170$
& $5.630 \pm 2.170$
& $59.000 \pm 5.200$
& $2.660 \pm 0.300$
& $\underline{1.687 \pm 0.121}$
& $0.089 \pm 0.006$ \\

& DC
& $21.110 \pm 3.130$
& $11.110 \pm 3.130$
& $64.000 \pm 9.900$
& $2.780 \pm 0.180$
& $\mathbf{1.283 \pm 0.100}$
& $0.255 \pm 0.012$ \\

& Mem0
& $12.160 \pm 0.840$
& $0.230 \pm 0.840$
& $62.500 \pm 2.500$
& $7.340 \pm 0.160$
& $4.932 \pm 0.110$
& $\underline{0.049 \pm 0.002}$ \\

& Tycho (adapted)
& $16.480 \pm 2.210$
& $5.350 \pm 2.210$
& $61.000 \pm 6.500$
& $4.700 \pm 0.610$
& $2.144 \pm 0.297$
& $0.124 \pm 0.020$ \\

& EBM (w/o stale)
& $\underline{23.280 \pm 2.700}$
& $\underline{12.280 \pm 2.700}$
& $\underline{67.000 \pm 7.800}$
& $\underline{2.250 \pm 0.210}$
& $6.154 \pm 0.603$
& $0.150 \pm 0.035$ \\

& EBM (w stale)
& $\mathbf{23.410 \pm 3.330}$
& $\mathbf{13.480 \pm 3.330}$
& $\mathbf{67.500 \pm 8.500}$
& $\mathbf{2.140 \pm 0.210}$
& $5.840 \pm 0.400$
& $0.160 \pm 0.020$ \\

\midrule

\multirow{8}{*}{Opus4.8}
& ICL
& $22.550 \pm 4.010$
& $9.750 \pm 4.010$
& $66.000 \pm 11.400$
& $2.310 \pm 0.129$
& $5.391 \pm 0.560$
& $\mathbf{0.028 \pm 0.012}$ \\

& ReAct
& $27.130 \pm 1.510$
& $11.270 \pm 1.510$
& $78.500 \pm 3.800$
& $\mathbf{2.120 \pm 0.130}$
& $5.244 \pm 0.569$
& $\underline{0.035 \pm 0.017}$ \\

& ACE$^\dagger$
& $20.440 \pm 2.860$
& $2.710 \pm 2.860$
& $60.830 \pm 8.040$
& $2.475 \pm 0.156$
& $2.343 \pm 0.239$
& $0.102 \pm 0.004$ \\

& DC
& $23.120 \pm 2.780$
& $8.990 \pm 2.780$
& $68.500 \pm 7.600$
& $2.495 \pm 0.108$
& $\mathbf{1.597 \pm 0.066}$
& $0.322 \pm 0.008$ \\

& Mem0$^\dagger$
& $21.290 \pm 2.590$
& $6.620 \pm 2.590$
& $70.000 \pm 6.610$
& $3.683 \pm 0.374$
& $3.816 \pm 0.314$
& $0.076 \pm 0.007$ \\

& Tycho (adapted)
& $25.450 \pm 1.500$
& $\underline{11.450 \pm 1.500}$
& $75.500 \pm 4.800$
& $2.380 \pm 0.101$
& $\underline{1.940 \pm 0.112}$
& $0.073 \pm 0.005$ \\

& EBM (w/o stale)
& $\underline{27.710 \pm 1.580}$
& $11.170 \pm 1.580$
& $\underline{80.000 \pm 4.700}$
& $\underline{2.230 \pm 0.120}$
& $7.173 \pm 0.668$
& $0.159 \pm 0.026$ \\

& EBM (w stale)
& $\mathbf{28.610 \pm 1.520}$
& $\mathbf{13.610 \pm 1.520}$
& $\mathbf{82.500 \pm 4.000}$
& $2.265 \pm 0.078$
& $7.088 \pm 0.707$
& $0.161 \pm 0.016$ \\

\bottomrule
\end{tabular}
\end{adjustbox}
\end{table*}

\begin{table*}[t]
\centering
\small
\setlength{\tabcolsep}{5pt}
\renewcommand{\arraystretch}{1.08}

\caption{
Detailed results on the Poker environment.
Cumulative rewards and gains are measured in big blinds (BB).
Results are averaged over five runs, except ACE and Mem0 with Opus4.8
($\dagger$), which are averaged over three complete successful runs,
excluding baseline and failed runs.
All values are reported as mean $\pm$ standard deviation.
Higher reward and gain are better, while lower token usage is better.
Best and second-best mean results within each backbone are bold and
underlined, respectively; these markings do not indicate statistical
significance.
Tycho (adapted) used only its textual notepad.
Token usage is measured in millions (M), including cache reads and writes
and Mem0 embedding consumption.
}
\label{tab:poker_full_results}

\begin{adjustbox}{max width=\textwidth}
\begin{tabular}{@{}llcccc@{}}
\toprule
\textbf{Model} &
\textbf{Method} &
\textbf{Reward (BB)} &
\textbf{Gain (BB)} &
\textbf{Input (M)} &
\textbf{Output (M)} \\
\midrule

\multirow{7}{*}{Qwen3.8}
& ICL
& $78.400 \pm 98.410$
& $-5.000 \pm 98.410$
& $3.197 \pm 0.449$
& $\mathbf{0.079 \pm 0.015}$ \\

& ReAct
& $60.200 \pm 48.960$
& $-156.000 \pm 48.960$
& $3.712 \pm 0.643$
& $\underline{0.088 \pm 0.028}$ \\

& ACE
& $76.340 \pm 65.350$
& $23.340 \pm 65.350$
& $\underline{0.816 \pm 0.198}$
& $0.177 \pm 0.046$ \\

& DC
& $12.400 \pm 25.630$
& $-103.000 \pm 25.630$
& $\mathbf{0.754 \pm 0.108}$
& $0.396 \pm 0.075$ \\

& Mem0
& $55.980 \pm 22.320$
& $-49.020 \pm 22.320$
& $2.405 \pm 0.539$
& $0.379 \pm 0.093$ \\

& Tycho (adapted)
& $\mathbf{290.900 \pm 349.850}$
& $\mathbf{88.200 \pm 349.850}$
& $6.906 \pm 1.890$
& $0.796 \pm 0.279$ \\

& EBM
& $\underline{141.060 \pm 101.080}$
& $\underline{41.060 \pm 101.080}$
& $13.018 \pm 2.076$
& $0.628 \pm 0.150$ \\

\midrule

\multirow{7}{*}{Sonnet4.6}
& ICL
& $172.820 \pm 26.400$
& $-32.880 \pm 26.400$
& $3.382 \pm 0.254$
& $\underline{0.023 \pm 0.003}$ \\

& ReAct
& $193.280 \pm 29.810$
& $-15.620 \pm 29.810$
& $2.916 \pm 0.259$
& $\mathbf{0.012 \pm 0.001}$ \\

& ACE
& $206.560 \pm 45.810$
& $\underline{23.060 \pm 45.810}$
& $\underline{1.420 \pm 0.211}$
& $0.102 \pm 0.013$ \\

& DC
& $110.380 \pm 32.630$
& $-87.420 \pm 32.630$
& $\mathbf{1.019 \pm 0.101}$
& $0.240 \pm 0.019$ \\

& Mem0
& $203.320 \pm 38.080$
& $-35.680 \pm 38.080$
& $1.977 \pm 0.061$
& $0.026 \pm 0.001$ \\

& Tycho (adapted)
& $\underline{223.320 \pm 23.090}$
& $\mathbf{52.820 \pm 23.090}$
& $1.423 \pm 0.107$
& $0.078 \pm 0.015$ \\

& EBM
& $\mathbf{238.160 \pm 76.260}$
& $0.460 \pm 76.260$
& $12.730 \pm 0.360$
& $0.110 \pm 0.021$ \\

\midrule

\multirow{7}{*}{Opus4.8}
& ICL
& $89.900 \pm 14.750$
& $-3.800 \pm 14.750$
& $7.117 \pm 0.512$
& $\mathbf{0.039 \pm 0.002}$ \\

& ReAct
& $85.840 \pm 17.700$
& $16.240 \pm 17.700$
& $7.580 \pm 0.977$
& $\mathbf{0.039 \pm 0.004}$ \\

& ACE$^\dagger$
& $89.900 \pm 23.820$
& $2.000 \pm 23.820$
& $2.389 \pm 0.358$
& $0.133 \pm 0.012$ \\

& DC
& $56.520 \pm 36.590$
& $-37.880 \pm 36.590$
& $\mathbf{1.490 \pm 0.162}$
& $0.316 \pm 0.027$ \\

& Mem0$^\dagger$
& $98.970 \pm 14.440$
& $31.370 \pm 14.440$
& $3.829 \pm 0.292$
& $0.114 \pm 0.013$ \\

& Tycho (adapted)
& $\underline{143.520 \pm 38.990}$
& $\underline{45.420 \pm 38.990}$
& $\underline{3.051 \pm 0.155}$
& $\underline{0.087 \pm 0.004}$ \\

& EBM
& $\mathbf{159.120 \pm 49.510}$
& $\mathbf{65.120 \pm 49.510}$
& $19.276 \pm 1.165$
& $0.184 \pm 0.008$ \\

\bottomrule
\end{tabular}
\end{adjustbox}
\end{table*}

\subsubsection{Main Results}
We report detailed results for the \textsc{Database} and \textsc{Poker} tasks in Table~\ref{tab:database_full_results} and Table~\ref{tab:poker_full_results}, respectively.

\subsubsection{Inference Cost}
\label{apdx:efficiency}

As shown in Table~\ref{tab:database_full_results} and Table~\ref{tab:poker_full_results}, EBM uses substantially more tokens than several baselines. To investigate this overhead, we broke down token consumption across the proposer, validator, and solver of Qwen3.8-27B. The proposer and solver accounted for most of the usage: 3.800M and 9.566M tokens on Poker, and 2.009M and 3.122M on Database, respectively. Inspecting their contexts revealed overhead from repeatedly including historical proposer plans: mutations, rationales, evidence references, and verification SQL, including rejected or superseded proposals.

We optimize the context of EBM by removing historical proposer plans from proposer and solver contexts while retaining raw interactions and the evidence-based update procedure. On Database, we additionally test dropping raw interaction history from the solver on top of this change. Table~\ref{tab:ebm-cost} reports total inference usage and task performance. The original baseline runs are the same as in the main comparison.

\begin{table}[htbp]
\centering\small
\caption{Qwen3.8-27B, five runs per method. Rewards are cumulative over 40 Database tasks or 60 Poker hands (BB), not per task. Accuracy and reward are mean $\pm$ SD; tokens are mean input plus output, in millions.}
\label{tab:ebm-cost}
\begin{adjustbox}{max width=\linewidth}
\begin{tabular}{lrrrrr}
\toprule
& \multicolumn{3}{c}{Database} & \multicolumn{2}{c}{Poker} \\
\cmidrule(lr){2-4} \cmidrule(lr){5-6}
Method & Reward $\uparrow$ & Acc. (\%) $\uparrow$ & Tokens $\downarrow$ & Reward (BB) $\uparrow$ & Tokens $\downarrow$ \\
\midrule
ICL & $16.79\pm1.71$ & $50.0\pm4.7$ & 4.206 & $78.40\pm98.41$ & 3.276 \\
ReAct & $20.83\pm6.43$ & $61.0\pm18.8$ & 4.544 & $60.20\pm48.96$ & 3.800 \\
ACE & $13.69\pm2.27$ & $59.5\pm8.4$ & 2.382 & $76.34\pm65.35$ & 0.993 \\
DC & $21.76\pm1.34$ & $66.5\pm2.9$ & 1.323 & $12.40\pm25.63$ & 1.150 \\
Mem0 & $17.17\pm2.24$ & $60.0\pm6.4$ & 4.004 & $55.98\pm22.32$ & 2.784 \\
Tycho (adapted) & $19.53\pm0.52$ & $78.5\pm2.2$ & 5.149 & $290.90\pm349.85$ & 7.702 \\
EBM & $25.16\pm3.08$ & $73.00\pm8.18$ & 5.473 & $141.06\pm101.08$ & 13.646 \\
EBM (Optimized) & $23.52\pm1.75$ & $69.00\pm4.87$ & 4.164 & $196.90\pm64.74$ & 3.979 \\
EBM (Optimized + pruning) & $24.44\pm1.85$ & $74.50\pm4.81$ & 2.694 & --- & --- \\
\bottomrule
\end{tabular}
\end{adjustbox}
\end{table}

The results show that context optimization substantially reduces EBM's inference cost while maintaining or improving task performance. On Database, optimized EBM achieves better results than several baselines at comparable token costs, while further solver-history pruning reduces inference cost without sacrificing performance. On Poker, context optimization substantially narrows the token gap with other methods while yielding higher observed mean rewards than the original EBM. These results demonstrate that EBM's inference overhead can be substantially reduced without compromising its effectiveness.

We treat each complete 60-hand run as one independent observation ($n=5$ per method) and compute unadjusted 95\% Welch confidence intervals for differences in cumulative reward on Poker. Optimized EBM has higher observed rewards than ReAct ($+136.70$ BB, $[51.90,\,221.50]$), ACE ($+120.56$ BB, $[25.69,\,215.43]$), DC ($+184.50$ BB, $[105.48,\,263.53]$), and Mem0 ($+140.92$ BB, $[61.90,\,219.95]$), with all four intervals excluding zero. However, the differences are not statistically conclusive against ICL ($+118.50$ BB, $[-6.37,\,243.38]$) or adapted Tycho ($-94.00$ BB, $[-524.83,\,336.84]$), whose intervals include zero. These intervals are not adjusted for multiple comparisons.

\subsubsection{Staleness Mechanism for EBM}
The core loop of EBM is general across tasks, while we introduce a task-specific adaptation for \textsc{Database}. In the default setting, after instance 20 is completed, the system notifies all agents that the database has changed. EBM explicitly incorporates this notification by marking all existing beliefs as \textsc{STALE}, indicating that they may no longer hold under the changed environment and should therefore be used with caution. Importantly, this notification is part of the environment and is visible to all methods; EBM does not receive any additional task-specific input beyond what is available to the other agents.

After notified drift, existing beliefs remain solver-visible as \textsc{STALE}. On revalidation, support restores \textsc{SUPPORTED}, refutation yields \textsc{CONTRADICTED}, and inconclusive evidence leaves the belief stale. For a proposed replacement, support installs a supported replacement, inconclusive evidence installs a hypothesized replacement, and refutation leaves the old belief unchanged. The usual inference and query costs apply.

We conduct an ablation study to evaluate the impact of this staleness mechanism. As shown in Table~\ref{tab:database_full_results}, removing the \textsc{STALE} status lowers mean reward by different amounts across backbones. EBM without the mechanism retains the highest mean reward among the baselines on \textsc{Database}, while its gain ranking varies by backbone. These results show that EBM remains competitive without this task-specific adaptation; they do not establish equivalence between the two variants.

\subsubsection{Component Ablation}

\begin{figure}[!t]
    \centering
    \includegraphics[width=1\linewidth]{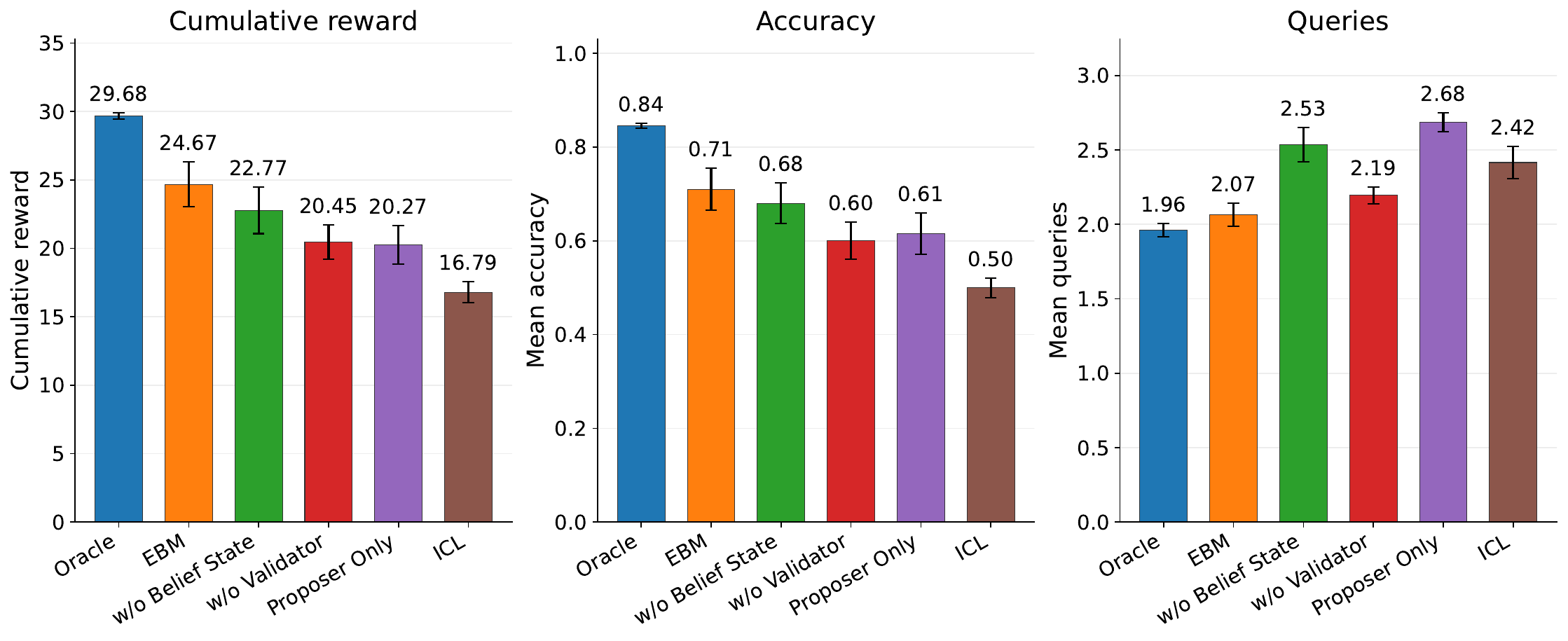}
    \caption{
    Component ablation of EBM on \textsc{Database} with Qwen3.8-27B.
    We report cumulative reward, mean accuracy, and mean query count.
    Results are averaged over five independent runs, with error bars denoting
    $\pm1$ SE.
    \emph{w/o Belief State} removes the persistent belief state from both the proposer and solver;
    \emph{Proposer Only} additionally removes the validator;
    \emph{w/o Validator} retains the persistent belief state but removes validation.
    The oracle is included as a reference for the remaining headroom.
    }
    \label{fig:decomposition}
\end{figure}

\begin{figure}[!ht]
    \centering
    \includegraphics[width=0.6\linewidth]{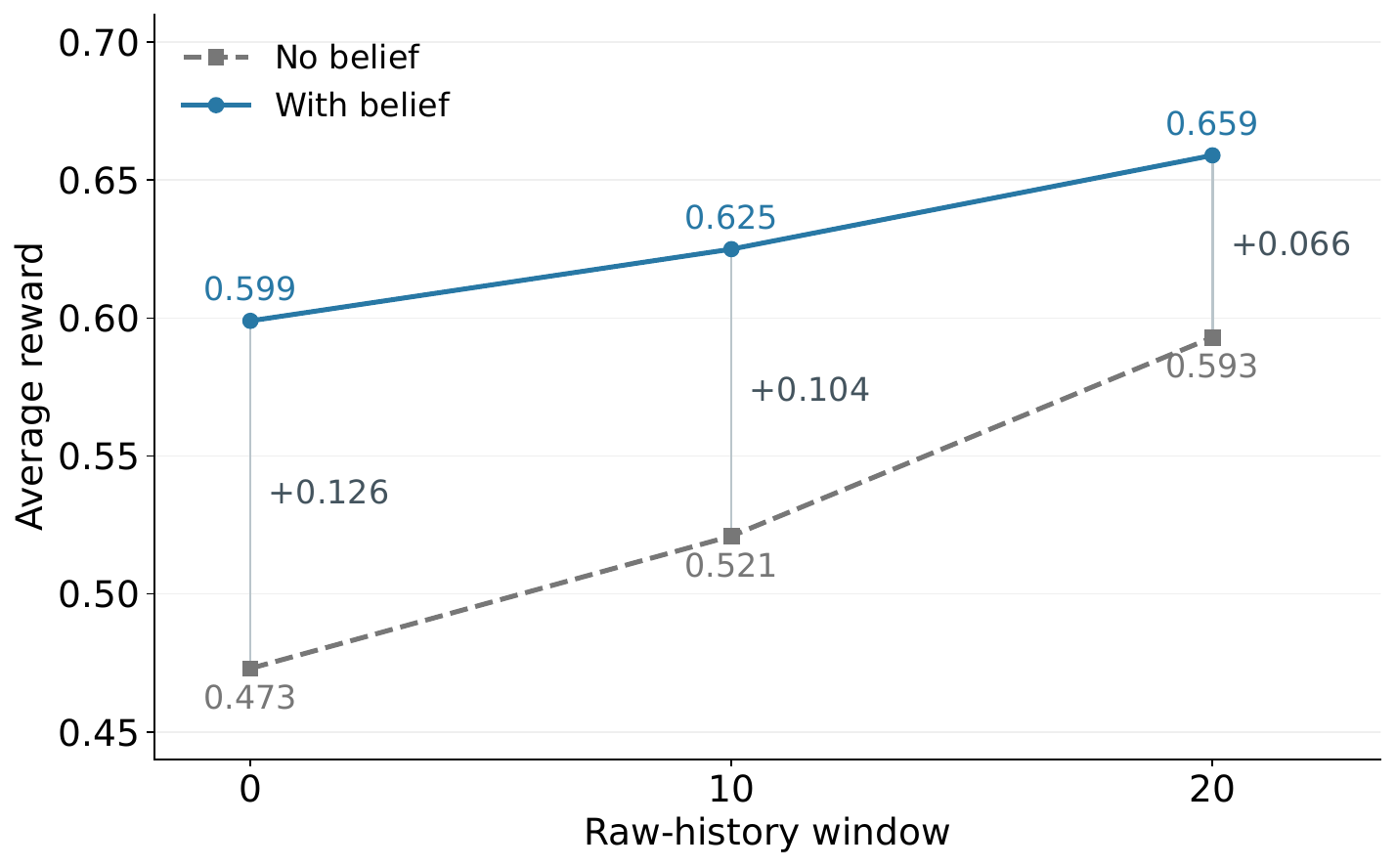}
    \caption{
    Effect of raw-history window size on the utility of persistent beliefs.
    Reward is evaluated with and without persistent beliefs while varying the
    number of recent task instances directly available to the model.
    We use only the first 20 no-drift \textsc{Database} instances, so the larger
    gain at shorter history windows cannot be explained by removing stale
    pre-drift information. The experiment measures the marginal utility of the
    persistent representation, but does not distinguish belief-state tracking
    from other forms of useful history compression.
    }
    \label{fig:history_window}
\end{figure}

Figure~\ref{fig:decomposition} provides the complete component-ablation metrics corresponding to Figure~\ref{fig:rq4}a. To disentangle the benefit of beliefs from any gains due to history truncation, we focus on the first 20 Database tasks, before any drift occurs. During this segment, EBM's 20-interaction raw-history window contains all preceding interactions at each step. As shown in Figure~\ref{fig:history_window}, adding beliefs still increases the average per-task reward from 0.593 to 0.659, even when the full interaction history is available. We use the pre-drift segment because, under drift, a shorter history window may also improve performance by discarding obsolete information, making it difficult to isolate the contribution of beliefs.

\subsubsection{Retention and solver-visible status}
\label{apdx:maintenance}

We compare two controls on the same 40-task Database stream used in EBM, using Qwen3.8-27B across five independent runs. The first, a proposition-list control, preserves the proposer–validator pipeline while removing belief-state maintenance. The proposer continues to generate evidence-backed proposals, which the validator may accept, revise, or discard. However, only the texts of validated propositions are retained; neither their supporting evidence nor their validation status is stored. The second, narrower control preserves EBM's original update procedure and removes only beliefs that remain marked \textsc{Hypothesized} at task boundaries. The results are reported in Table~\ref{tab:rq4_memory_ablation}. Both variants perform substantially worse than EBM. The proposition-list baseline incurs a reduction of 0.1617 in average reward and 17.5 percentage points in accuracy, while removing hypothesis retention leads to reductions of 0.1120 and 12.5 percentage points, respectively. These results highlight the importance of maintaining an evolving belief state, particularly retaining unresolved propositions for subsequent validation, refinement, or rejection.

To examine how solver-visible information affects performance, we replay checkpoints from a single original 40-task Database run, conducting three replays per condition (Table~\ref{tab:ebm-labels}). The memoryless solver receives cumulative propositions under four configurations, varying whether status labels are shown and whether contradicted propositions are omitted or exposed, either in negated form or their original wording. 
Overall, making status labels visible to the solver has no clear effect on performance. Importantly, the replayed propositions have already been shaped by belief statuses during the proposer--validator process. Thus, this experiment examines the additional effect of exposing status labels to the solver, rather than the overall influence of belief status on the propositions it receives.

\begin{table}[htbp]
\centering\small
\caption{Fixed-checkpoint replay on Database (mean $\pm$ SD across three replays of the same learned memory, rather than three independently learned memories). Accuracy is reported as a percentage.}
\label{tab:ebm-labels}
\begin{adjustbox}{max width=\linewidth}
\begin{tabular}{llrrr}
\toprule
Labels & Contradicted claims & Reward & Accuracy & Queries \\
\midrule
Shown & Omitted & $0.6217\pm0.0293$ & $72.50\pm4.33$ & $2.192\pm0.072$ \\
Hidden & Omitted & $0.6450\pm0.0044$ & $75.00\pm0.00$ & $2.192\pm0.072$ \\
Hidden & Negated & $0.6472\pm0.0120$ & $75.83\pm1.44$ & $2.134\pm0.191$ \\
Shown & Original & $0.6567\pm0.0101$ & $76.67\pm1.44$ & $2.083\pm0.138$ \\
\bottomrule
\end{tabular}
\end{adjustbox}
\end{table}

\subsubsection{Prompt and role sensitivity}
\label{apdx:sensitivity}

Table~\ref{tab:prompt-role} examines the sensitivity of EBM to prompt wording and component role assignments. For prompt wording, we use GPT-6-Astra to paraphrase the instructions for the proposer, validator, and solver while preserving the original workflow, decision rules, and output constraints. The results on DB show only modest changes in performance, suggesting that EBM is relatively robust to prompt wording.

We further evaluate mixed configurations of the three components while keeping the solver fixed at 9B. The results show a consistent improvement as the proposer and validator are scaled up: cumulative reward increases from 5.468 when both use 9B models to 14.712 when both use 27B models. Using a 27B validator with a 9B proposer achieves an intermediate cumulative reward of 9.488. These results suggest that stronger proposer and validator components can improve EBM performance even with a fixed 9B solver.

\begin{table}[htbp]
\centering
\small
\caption{Prompt and role sensitivity on Database. Panel (a) reports run means, based on five runs for Original and three runs for Paraphrased. Panel (b) reports mean cumulative reward over three runs per configuration. Cumulative reward is computed by multiplying per-task reward by 40. 9B denotes Qwen3.5-9B and 27B denotes Qwen3.8-27B.}
\label{tab:prompt-role}

\begin{minipage}[t]{0.49\linewidth}
\centering
\textbf{(a) Prompt wording}\\
\textit{(all roles 27B)}
\smallskip

\begin{tabular}{@{}lrrr@{}}
\toprule
Prompt & Cum. reward & Acc. (\%) & Queries/task \\
\midrule
Original & 25.160 & 73.00 & 2.090 \\
Paraphrased & 24.224 & 70.83 & 2.150 \\
\bottomrule
\end{tabular}
\end{minipage}
\hfill
\begin{minipage}[t]{0.49\linewidth}
\centering
\textbf{(b) Role assignment}\\
\textit{(fixed 9B solver)}
\smallskip

\begin{tabular}{@{}lllr@{}}
\toprule
Proposer & Validator & Solver & Cum. reward \\
\midrule
9B & 9B & 9B & 5.468 \\
9B & 27B & 9B & 9.488 \\
27B & 27B & 9B & 14.712 \\
\bottomrule
\end{tabular}
\end{minipage}
\end{table}

\subsection{Additional Example of Belief Revision}
\label{apdx:additional-case}

\begin{table}[!ht]
\caption{\textbf{Belief refinement in EBM.}
An example of a persistent belief revised after broader interaction reveals more evidence.
The full-table counts establish that \texttt{prc\_usd} and
\texttt{prc/100} are not universally equivalent.}
\label{tab:case-study-price}

\centering
\small
\setlength{\tabcolsep}{5pt}

\begin{tabularx}{\linewidth}{
    @{}
    >{\raggedright\arraybackslash}X
    >{\centering\arraybackslash}p{0.17\linewidth}
    >{\raggedright\arraybackslash}X
    @{}
}
\toprule

\textbf{Earlier belief}
& \textbf{Status change}
& \textbf{Updated belief} \\

\midrule

\texttt{prc\_usd} equals \texttt{prc/100};
the two fields are treated as equivalent representations of list price.
&
\mbox{\textsc{Supported}}\newline
$\rightarrow$\newline
\mbox{\textsc{Supported}}
&
\texttt{prc\_usd} equals \texttt{prc/100} for most rows,
but the two fields are not universally equivalent.
\\[1mm]

\midrule

\multicolumn{3}{@{}p{\linewidth}@{}}{
\textbf{Observed evidence.}
Among 6,570 rows with positive \texttt{prc},
6,346 satisfy \texttt{prc\_usd = prc/100},
while 224 either violate the equality or have
\texttt{prc\_usd IS NULL}.
}
\\

\bottomrule
\end{tabularx}

\end{table}

Table~\ref{tab:case-study-price} shows a second form of belief revision,
where broader evidence weakens an initially overgeneralized relation.
The core relation remains supported but is narrowed in scope as additional
evidence reveals systematic exceptions.

\subsection{Judge Prompt for Factual Correctness}
\label{adpx:judge}

We use GPT-6-Astra as the judge to assess the factual correctness of each persistent belief. The evaluated beliefs are sampled from five independent runs.

The following templates present the prompts used in RQ4 of the main text to evaluate each belief against the corresponding ground truth. To avoid biasing the judgment, we provide the judge only with the belief statement and do not reveal the status assigned by the validator.

\promptfile{GPT-6-Astra Judge}{appendix/judge_prompt.txt}

\clearpage
\subsection{Shared Prompt Templates}

The following templates provide the shared instructions for each role. Task-specific interface descriptions and output schemas are omitted from these templates.

\promptfile{Proposer}{appendix/proposer_prompt.txt}
\promptfile{Validator}{appendix/validator_prompt.txt}
\promptfile{Solver}{appendix/solver_prompt.txt}

\section{Task-Specific Evidence Acquisition}
\label{apdx:task_adaptation}

In Eq.~\ref{eq:proposal}, $P$ includes the acquisition of evidence for each
candidate mutation. A returned pair $(m_{t,i},e_{t,i})$ contains retrieved or
observed evidence, not merely a request for a probe. The acquisition mechanism
depends on the environment's interaction constraints.

\paragraph{\textsc{Database}.}
The database environment supports both history-based evidence retrieval and
active verification. For a proposed mutation \(m_{t,i}\), the proposer may
retrieve relevant evidence from previously observed interactions,
\[
e_{t,i}
=
\Call{RetrieveEvidence}{H_{t-1},m_{t,i}},
\]
when the accumulated history already contains an eligible observation for
evaluating the proposal.

Alternatively, when additional verification is useful, the proposer may issue
a permitted verification query targeted at the proposed mutation:
\[
a_{t,i}^{\mathrm{ver}}
=
\Call{ConstructVerification}{x_t,m_{t,i}},
\qquad
e_{t,i}
=
\Call{ExecuteAndObserve}{a_{t,i}^{\mathrm{ver}}}.
\]

Retrieving an existing observation costs no new query. Constructing a verification query costs inference tokens; executing it consumes one of the 15 SQL queries shared with the solver. At most one active verification probe is allowed per task. An empty result or execution error is still returned to the validator as evidence and still consumes a query. The validator, not an error handler, determines whether the observation supports, refutes, or leaves the claim unresolved.

\paragraph{\textsc{Poker}.}
The poker environment does not permit additional information-gathering actions
solely for belief verification. Consequently, evidence for each proposed
mutation must be retrieved from interactions that have already occurred:
\[
e_{t,i}
=
\Call{RetrieveEvidence}{H_{t-1},m_{t,i}}.
\]
In both settings, the proposer may return no candidate updates,
i.e., \(\Delta B_t=\emptyset\). The acquisition equations describe candidates
for which non-empty eligible evidence can be obtained under the task interface;
this evidence may still be inconclusive.

\section{Belief Update Rules}
\label{apdx:epistemic_updates}

The validator distinguishes an evidence verdict from the stored proposition status. Its verdict is \textsc{Support}, \textsc{Refute}, or \textsc{Inconclusive}; the resulting status also depends on the proposed operation. Table~\ref{tab:epistemic_transitions} summarizes the shared validator prompt. Semantic duplicates are not applied. Each mutation is assessed independently, including when multiple mutations cite the same evidence record. Final correctness or reward can motivate an investigation but does not replace evidence for the scoped environment proposition.

The manuscript label \textsc{Hypothesized} corresponds to the constant
\texttt{HYPOTHESIS} in the shared prompts.

\begin{table}[ht]
\centering
\small
\caption{Status transitions specified by the shared validator prompt. ``Preserve'' means that the target proposition and its current status remain unchanged. A replacement changes the statement within the same semantic slot. The task-specific \textsc{Stale} extension is described separately in Appendix~\ref{apdx:experimental_details}.}
\label{tab:epistemic_transitions}
\begin{tabular}{llll}
\toprule
Operation & \textsc{Support} & \textsc{Refute} & \textsc{Inconclusive} \\
\midrule
Add & \textsc{Supported} & \textsc{Contradicted} & \textsc{Hypothesized} \\
Revalidate & \textsc{Supported} & \textsc{Contradicted} & Preserve \\
Replace & \textsc{Supported} & Preserve & \textsc{Hypothesized} \\
Invalidate & Preserve & \textsc{Contradicted} & Preserve \\
\bottomrule
\end{tabular}
\end{table}

For example, an inconclusive revalidation leaves a \textsc{Hypothesized} belief unresolved and leaves a \textsc{Supported} proposition supported. The latter transition does not encode a reduction in confidence: the shared state representation uses discrete assessments rather than calibrated probabilities. A proposed replacement with inconclusive evidence instead produces a new \textsc{Hypothesized} belief; a refuted replacement is rejected and the original target is preserved. These rules permit later evidence to revise prior assessments without requiring each new task to reconstruct all propositions from raw history.

\end{document}